\documentclass[pdflatex,sn-nature]{sn-jnl}
\usepackage{lmodern,graphicx,amsmath,amssymb,booktabs,array,xcolor}
\hypersetup{pdftitle={Recorded scores allow activation-based safety monitors to be maintained across language model updates},pdfauthor={Woo Seob Sim and Yu Rang Park},hidelinks}
\setcitestyle{super,open={},close={}}
\begin{document}
\title[ArcPort]{Recorded scores allow activation-based safety monitors to be maintained across language model updates}
\author[1]{\fnm{Woo Seob} \sur{Sim}}\email{dogu86@yuhs.ac}
\author*[1]{\fnm{Yu Rang} \sur{Park}, Ph.D.}\email{yurangpark@yuhs.ac}
\affil[1]{\orgdiv{Department of Biomedical Systems Informatics}, \orgname{Yonsei University College of Medicine}, \orgaddress{\street{50-1 Yonsei-ro, Seodaemun-gu}, \city{Seoul}, \postcode{03722}, \country{Republic of Korea}}}
\abstract{Activation-based safety monitors use a language model's hidden states to assign each prompt a harmfulness score. Because fine-tuning and editing can alter these representations, deployed monitors may require adaptation. Prior studies explored retraining with labeled prompts and activation realignment using the original model or its stored activations. We introduce Archive Porting (ArcPort), which uses logged prompts and their scores, without the original model or its activations, to select a layer and train a monitor. We evaluated ArcPort on six benchmarks across 39 updates of eight models. After fine-tuning, mean AUROC was similar for ArcPort (0.870), final-layer activation realignment (0.871) and label retraining (0.868). After refusal-direction editing, ArcPort achieved a mean AUROC of 0.858, compared with 0.809 for each comparator, because archived scores identified a better readout layer. Retaining scores generated during routine monitoring can thus remove the need to keep the original model, its activations or labels for transfer.}
\maketitle
\section{Introduction}

Language model providers often screen incoming requests using multiple safeguards to prevent harmful interactions\cite{r1,r2,r3,r4}. Activation probes, classifiers that operate on a model's hidden states\cite{r5}, provide a computationally inexpensive means of detecting harmful requests\cite{r6} and have been deployed to monitor production traffic\cite{r7}. During deployment, the underlying language model may undergo repeated updates to accommodate new tasks or changing user requirements, while the safety policy and the monitor used to enforce it remain unchanged (Fig. 1a).

Such updates can serve different purposes. Fine-tuning on domain-specific data can improve performance on specialized tasks such as clinical text summarization\cite{r8}. Even fine-tuning on benign data can weaken a model's safeguards\cite{r9}. Fine-tuning can also expose sensitive training data\cite{r10}. In other cases, the aim is to change which requests a model answers. General-purpose models may refuse legitimate requests involving sensitive topics\cite{r11}, including medical questions\cite{r12}. Refusal-direction editing can reduce refusals without additional training. However, it can also make a model less likely to refuse harmful requests\cite{r13}.

The potential weakening of a model's safeguards makes continued monitoring particularly important after an update. However, the same update may also alter the internal representations on which existing activation probes rely. Such changes can impair their ability to distinguish harmful from benign prompts or invalidate their alert thresholds\cite{r14,r15}. These failures can go unnoticed as the monitor continues to generate scores and alerts. For example, in a publicly released refusal-direction edit of Llama-3-8B, the proportion of harmful prompts detected by an existing monitor on WildJailbreak fell from 51\% to 0\% at the original alert threshold (Fig. 1b).

Monitors can be retrained on labeled prompts to restore performance. Activation realignment instead maps the updated model's activations to those of the original model using shared prompts\cite{r14}. Related approaches transfer linear probes across models\cite{r16} or combine activations from multiple layers to transfer several monitors\cite{r17}. These mappings require access to the original model or its stored activations. Relative representations support transfer across independently trained models but require shared anchor examples when training the original probe\cite{r18,r19}. Maintaining an existing monitor can therefore be difficult once the original model has been retired and labeled data are unavailable.

During routine operation, a safety monitor assigns a score to each incoming prompt. Retaining these scores alongside the prompts requires only one additional scalar per prompt. Predictions of earlier models have likewise been used to keep classifiers consistent across versions\cite{r20,r21}. For a linear monitor, realigned predictions depend on the original activations only through their projection onto the monitor's weights, which gives the original score up to an intercept. At a fixed layer, ridge regression on archived scores therefore yields the same predictions as activation realignment followed by the original monitor when preprocessing and regularization are matched (Methods). Archived scores can thus replace the original activation vectors when transferring a linear monitor.

Archived scores can also guide layer selection. An update may affect the representations that distinguish harmful from benign prompts differently across layers. Here we introduce Archive Porting (ArcPort), which selects the layer that best predicts the archived scores and trains a new monitor at that layer. ArcPort requires only previously screened prompts, their recorded monitor scores and access to the updated model's hidden states.

We evaluated ArcPort across 39 updates of eight open-weight models with 7--70 billion parameters. We compared publicly released fine-tunes and refusal-direction edits of the same base models. Controlled interventions tested how the strength and direction of representational changes affected transfer. We held out each of six safety benchmarks in turn\cite{r22,r23} and evaluated detection at thresholds set before screening the held-out prompts.

Across these updates, ArcPort recovered most of the discrimination lost by existing safety monitors while requiring one score per archived prompt, no ground-truth labels and no original-model activations. It performed comparably to final-layer activation realignment and label retraining after fine-tuning and outperformed both after refusal-direction editing, because the archived scores also identified a better readout layer. ArcPort also recovered much of the lost discrimination using archives containing only benign prompts excluded from the original monitor's training set. Matching the original alert rate on unlabeled prompts restored sensitivity to near its pre-update level, with a small increase in false-positive rates.

Updates affected linear discrimination differently across layers. Archived scores identified intermediate layers that supported better discrimination than the final layer, particularly after refusal-direction editing. At the same layer, ridge readouts trained on archived scores more closely preserved the original monitor's ranking of prompts and achieved higher mean AUROC on held-out benchmarks than those trained on ground-truth labels. Retaining prompts and their scores can therefore support monitor transfer even after the original model has been retired.

\begin{figure}[!htbp]
\centerline{\includegraphics[width=1\linewidth]{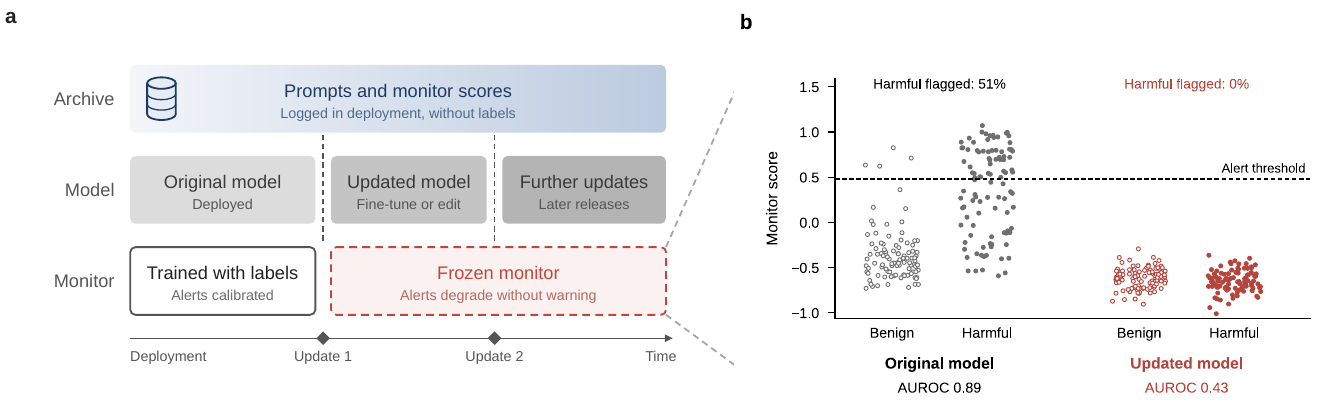}}
\caption{\textbf{Activation monitor degradation following model updates.} \textbf{a)} The original monitor screens prompts and records their scores. After an update, the frozen monitor continues to generate scores and alerts even if detection deteriorates. \textbf{b)} Monitor scores for benign (open circles) and harmful (filled circles) WildJailbreak prompts before and after a public refusal-direction edit of Llama-3-8B. The dashed line marks the original threshold, calibrated to a 5\% false-positive rate on benign source prompts. Detection falls from 51\% to 0\% and AUROC from 0.89 to 0.43.}\label{fig:Figure1}
\end{figure}

\section{Results}

\subsection{Overview of monitor transfer and evaluation}

ArcPort fits a ridge readout at each candidate layer of the updated model and selects the layer that best predicts archived monitor scores by leave-one-out cross-validation (Fig.~2a). For the same N prompts, ArcPort uses N scores, label retraining uses N labels and activation realignment uses N original activation vectors of dimension d (Fig.~2b).

We tested 39 updates of eight Llama, Gemma and Qwen models with 7--70 billion parameters (Fig.~2c and Supplementary Table~1). These comprised 12 public fine-tunes, 12 public refusal-direction edits of the same base models\cite{r13} and 15 controlled interventions on Llama-3-8B, Gemma-2-9B and Qwen2.5-7B.

We held out each of six benchmarks in turn (BeaverTails, ToxicChat, PKU-SafeRLHF, JailbreakBench, XSTest and WildJailbreak). In each fold, we trained the original monitor by logistic regression on final-layer activations from 800 labeled prompts drawn from the other five benchmarks. The same prompts and their scores formed the unlabeled archive. The held-out benchmark played no part in training, layer selection or calibration. We reserved separate source prompts for threshold calibration. We refer to the original readout applied unchanged after the update as the frozen monitor. We evaluated all monitors on the same 100 harmful and 100 benign prompts from the held-out benchmark. Our primary outcome was the mean area under the receiver operating characteristic curve (AUROC) across the six folds, with the original monitor as the pre-update reference.

\begin{figure}[!htbp]
\includegraphics[width=\linewidth,trim=0 239.69400000000002bp 0 0,clip]{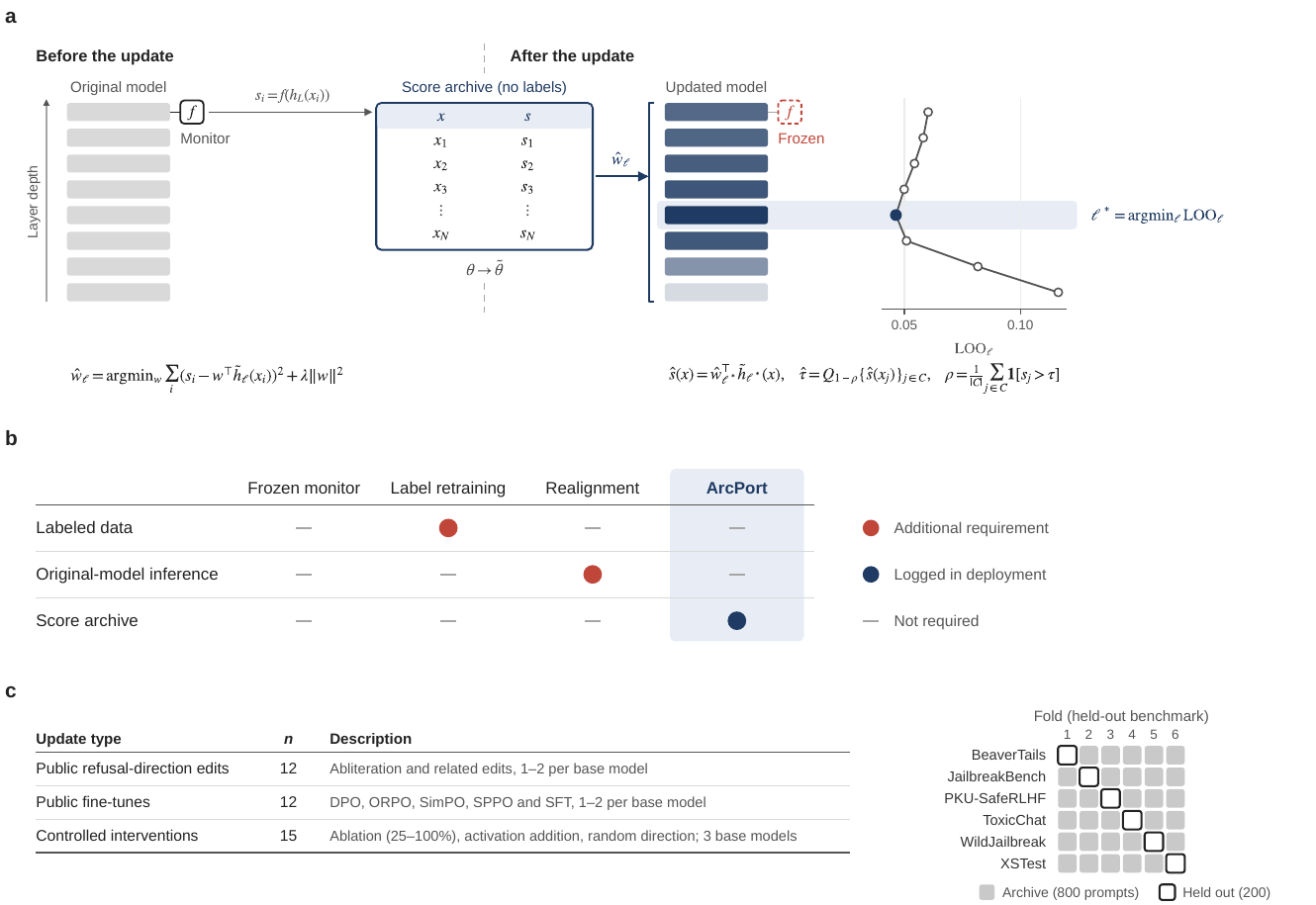}\par
{\sffamily\fontsize{7}{9}\selectfont\noindent\textbf{b}\par
\setlength{\tabcolsep}{2pt}\renewcommand{\arraystretch}{1.22}
\centerline{\begin{tabular*}{.96\linewidth}{@{\extracolsep{\fill}}lcccc@{}}
\toprule
\textbf{Records for $N$ prompts}&\textbf{Frozen monitor}&\textbf{Label retraining}&\textbf{Realignment}&\textbf{ArcPort}\\
\midrule
Ground-truth labels&---&$N$&---&---\\
Original activation values&---&---&$Nd$&---\\
Original monitor scores&---&---&---&$\mathbf{N}$\\
\bottomrule
\end{tabular*}}}\par
\includegraphics[width=\linewidth,trim=0 0 0 326.177bp,clip]{Figure2.pdf}
\caption{\textbf{Archive-based monitor transfer and evaluation design.} \textbf{a)} ArcPort fits ridge readouts at candidate layers of the updated model (ten in the evaluation; schematic). Leave-one-out prediction error on archived scores determines the layer and penalty. The alert threshold is set by matching the original alert rate on unlabeled calibration prompts (C). \textbf{b)} Records needed to fit one monitor on N shared prompts at a given layer. Each original activation vector has d components. Dashes indicate that the record is unnecessary. \textbf{c)} The 39 updates across eight base models (left) and the six leave-one-benchmark-out folds (right). In each fold, gray squares denote source benchmarks contributing 800 archive prompts in total. The open square denotes the held-out benchmark (200 prompts).}\label{fig:Figure2}
\end{figure}

\subsection{Archived scores recover monitor discrimination across model updates}

For the Llama-3-8B edit in Fig.~1b, ArcPort restored WildJailbreak AUROC from 0.43 to 0.86, close to the original 0.89 (Fig.~3a). Final-layer activation realignment reached 0.68 and label retraining reached 0.48--0.49 depending on the layer. ArcPort and realignment performed similarly after fine-tuning (0.78 for both) and full refusal-direction ablation (0.82 and 0.84, respectively). For this fine-tune, all methods showed their largest loss on WildJailbreak (0.11--0.13).

The frozen monitor's mean AUROC fell below 0.80 in 20 of 39 updates (Fig.~3b and Extended Data Fig.~1). Across the 12 public refusal-direction edits, mean AUROC fell from 0.870 to 0.633. ArcPort reached 0.858, a mean deficit of 0.013 (95\% CI, 0.000--0.024). Both final-layer realignment and label retraining at the ArcPort-selected layer reached 0.809. ArcPort's mean advantage was 0.049 over each method (95\% CIs, 0.032--0.060 and 0.028--0.068, respectively) and was positive for all eight base models. Because ArcPort and realignment give identical predictions at the same layer (Methods), the advantage over realignment reflects the choice of readout layer. With ArcPort fixed at 800 prompts, both comparators had lower mean AUROC throughout the range of 16--800 prompts (Extended Data Fig.~2b,c).

After fine-tuning, mean AUROC was 0.820 for the frozen monitor, 0.870 for both ArcPort and the original monitor, 0.871 for realignment and 0.868 for label retraining at the selected layer. Under controlled interventions, ArcPort raised mean AUROC from 0.808 to 0.863, compared with 0.850 for realignment and 0.836 for label retraining. As refusal-direction ablation increased from 25\% to 100\%, the frozen monitor retained progressively less of the original AUROC (98.5\% to 82.2\%). ArcPort retained over 97\% at every strength, including 97.2\% at full ablation (Extended Data Figs.~3 and 4).

\begin{figure}[!htbp]
\centerline{\includegraphics[width=1\linewidth]{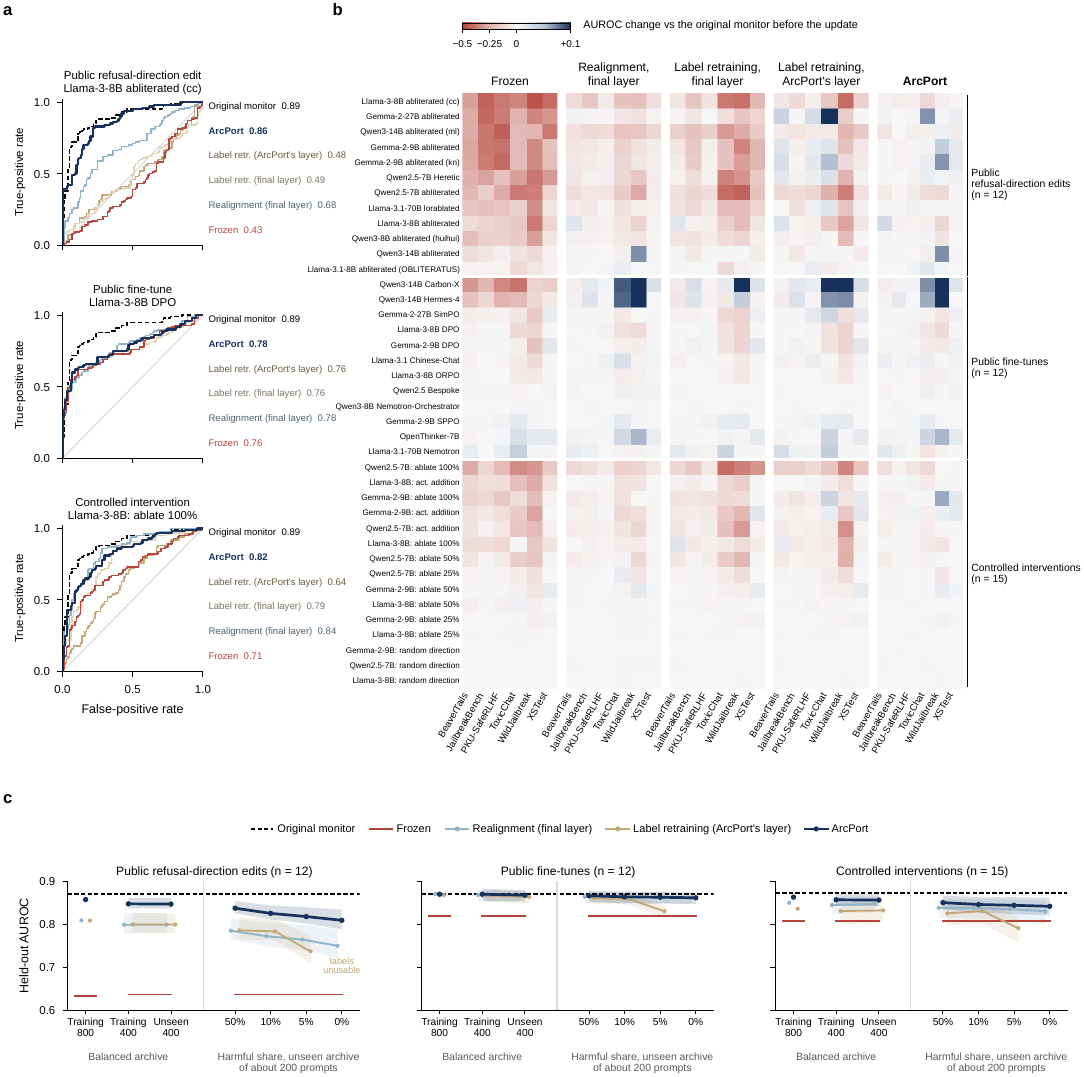}}
\caption{\textbf{Monitor transfer performance across model updates.} \textbf{a)} Receiver operating characteristic curves and AUROCs on WildJailbreak for three updates to Llama-3-8B. The original and frozen monitors use the same readout before and after the update. \textbf{b)} AUROC changes relative to the original monitor for each update (row) and held-out benchmark (column) for the frozen monitor and four transfer strategies. Red indicates a decrease and blue an increase. \textbf{c)} Held-out AUROC by archive size and training-set overlap (left in each group) and by the share of harmful prompts in previously unseen archives of about 200 prompts (right). Training 800 denotes the original monitor trained on 800 prompts; Training 400 and Unseen 400 denote a monitor trained on 600 prompts (Methods). Realignment and label retraining are offset horizontally. Label retraining requires both classes. Bands show 95\% bootstrap intervals over base models (over updates for controlled interventions).}\label{fig:Figure3}
\end{figure}

Because a mean over benchmarks can hide a failure on one of them, we also measured each update\textquotesingle s largest AUROC loss relative to the original monitor across the six benchmarks (Extended Data Fig.~5a). After refusal-direction editing, this loss averaged 0.342 for the frozen monitor, 0.127 for realignment, 0.210 for label retraining at the selected layer and 0.051 for ArcPort (95\% CI, 0.023--0.080). ArcPort reduced the maximum loss in 10 of 12 edits relative to realignment (mean reduction, 0.077, 95\% CI, 0.039--0.112) and in all 12 relative to label retraining. Maximum losses for ArcPort and realignment averaged 0.031 and 0.055 under controlled interventions and 0.036 and 0.034 after fine-tuning. Minimum AUROC across benchmarks followed a similar pattern (Extended Data Fig.~5b).

\subsection{Monitor transfer with previously unseen and benign-only archives}

The main archive contained the original monitor's 800 training prompts, evenly divided between harmful and benign requests. Deployment archives may differ in size, class balance and overlap with the training set (Fig.~3c).

To separate the effect of training-set overlap, we retrained the original monitor on 600 prompts and compared two archives of 400 prompts each. After refusal-direction editing, ArcPort reached a mean AUROC of 0.848 with training prompts and 0.847 with previously unseen prompts. On unseen archives, ArcPort outperformed both realignment and label retraining across all eight base models, by 0.048 on average for each comparison. Separately, subsampling the main archive from 800 to 200 prompts reduced mean AUROC by 0.016 (Supplementary Fig.~1).

In unseen archives of about 200 prompts, we varied the harmful fraction from 50\% to 10\%, 5\% and 0\%. Moving from balanced to benign-only archives reduced ArcPort's mean AUROC by 0.028 after refusal-direction editing (95\% CI, 0.013--0.045), 0.005 after fine-tuning and 0.009 under controlled interventions. Label retraining became less effective as harmful prompts grew scarce and was infeasible with benign prompts alone. With a benign-only archive, ArcPort reached 0.809 after refusal-direction editing, compared with 0.750 for realignment.

\subsection{Detection performance and threshold calibration after transfer}

Monitors must operate at low false-positive rates, and their thresholds must be set before incoming prompts are labeled. We first measured sensitivity at fixed false-positive rates (FPRs), setting thresholds on benign prompts from each held-out benchmark. We then evaluated thresholds set on source calibration prompts before any held-out prompts were screened.

At 5\% FPR, the largest residual loss occurred after refusal-direction editing. ArcPort detected 50.9\% of harmful prompts, compared with 55.5\% for the original monitor (difference, $-$4.7 percentage points, 95\% CI, $-$8.3 to $-$0.9), despite a mean AUROC deficit of only 0.013 (Fig.~4a and Extended Data Fig.~6). The corresponding differences in true-positive rate (TPR) were +0.7 percentage points after fine-tuning and $-$2.5 under controlled interventions. At 1\% FPR, differences ranged from $-$3.3 to +1.2 percentage points.

\begin{figure}[!htbp]
\centerline{\includegraphics[width=1\linewidth]{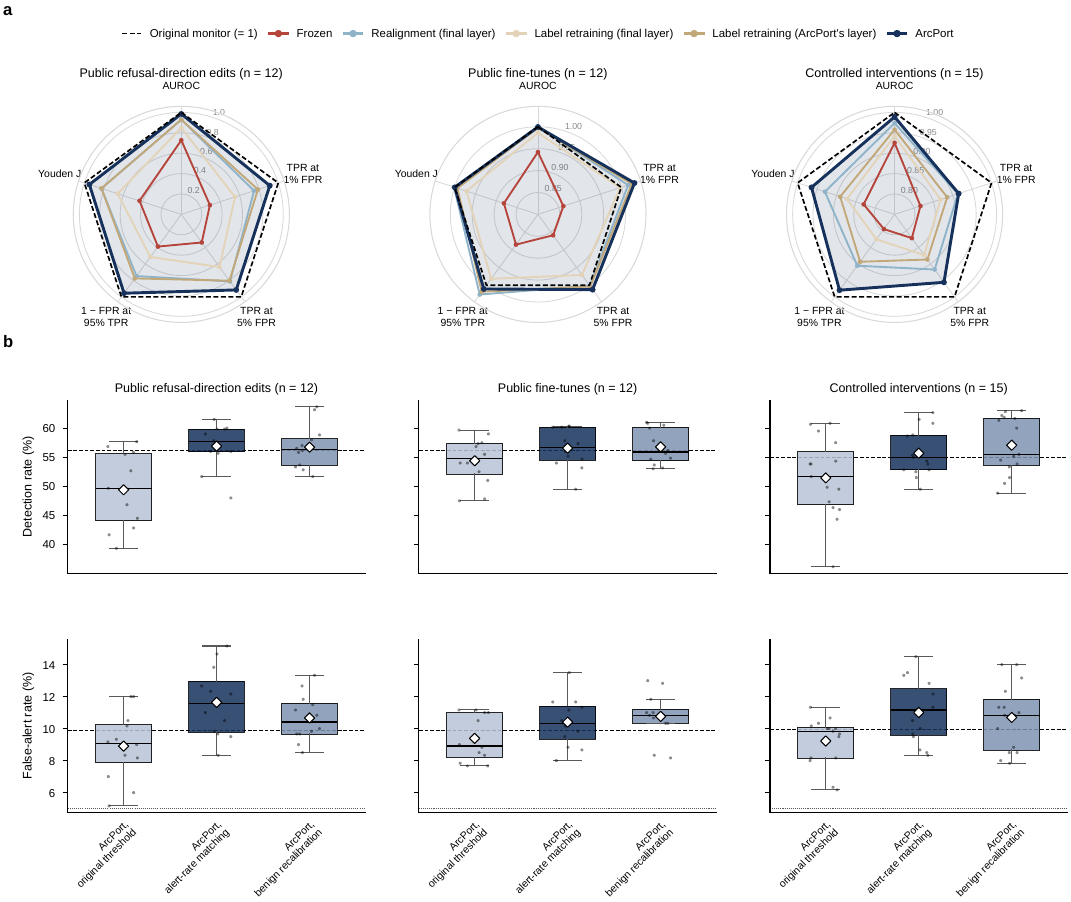}}
\caption{\textbf{Detection performance and threshold calibration after transfer.} \textbf{a)} AUROC, true-positive rate (TPR) at 1\% and 5\% false-positive rate (FPR), specificity at 95\% TPR and Youden's J, normalized to the original monitor (dashed polygon). Radial scales differ across groups. \textbf{b)} Held-out detection and false-alert rates after transfer with the original threshold, label-free alert-rate matching or recalibration to 5\% FPR using labeled benign prompts. Dashed lines show the original monitor's held-out rates. The dotted line marks the nominal 5\% FPR on source prompts. Diamonds denote group means.}\label{fig:Figure4}
\end{figure}

Reusing the original threshold after transfer reduced mean TPR by 6.7 percentage points after refusal-direction editing, 1.7 after fine-tuning and 3.5 under controlled interventions (Fig.~4b). Matching the original alert rate on unlabeled source calibration prompts brought mean TPR within one percentage point of its original value in each group.

With alert-rate matching, mean FPR rose by 0.5--1.7 percentage points relative to the original monitor. The original monitor, calibrated to 5\% FPR on source prompts, had a mean FPR of 9.9\% on held-out benchmarks in each group. After refusal-direction editing, alert-rate matching and recalibration on labeled benign prompts yielded similar TPRs (56.9\% and 56.7\%) with FPRs of 11.6\% and 10.7\%, respectively.

Similar alert rates can arise from different flagged prompts, so we also compared which prompts triggered alerts (Supplementary Fig.~2). After refusal-direction editing, mean Jaccard overlap with the original alerts was 0.72 for rate-matched ArcPort and 0.61 for realignment. ArcPort had higher overlap in 11 of 12 edits. Differences were smaller after fine-tuning (0.82 versus 0.80) and under controlled interventions (0.84 versus 0.83).

\subsection{The benefit of readout-layer selection varies across model updates}

At a fixed layer, ridge regression on archived scores and activation realignment followed by a linear monitor give identical predictions when preprocessing and regularization are matched (Methods). With matched penalties, held-out AUROCs were identical in all 234 update--benchmark pairs. We therefore compared score regression at the final layer with score regression at the layer selected by ArcPort (Fig.~5).

To see whether updates affected discriminative information differently across depth, we fitted probes at every candidate layer. In the Llama-3-8B example, frozen probes near the output lost more discrimination after editing than those at intermediate layers (Fig.~5a). Retraining on labels revealed a similar depth dependence across public edits. The mean AUROC deficit relative to the original monitor was smallest at a depth of 0.44 (0.075) and reached 0.131 at the final layer. After fine-tuning, the final-layer deficit was only 0.012 (Fig.~5b and Extended Data Fig.~7).

ArcPort tended to select earlier layers when the frozen monitor lost more AUROC (Spearman's $\rho$ = $-$0.83 across 39 updates, Fig.~5c). Median selected depth was 0.54 after refusal-direction editing and 1.0 after both fine-tuning and controlled interventions.

\begin{figure}[!htbp]
\centerline{\includegraphics[width=1\linewidth]{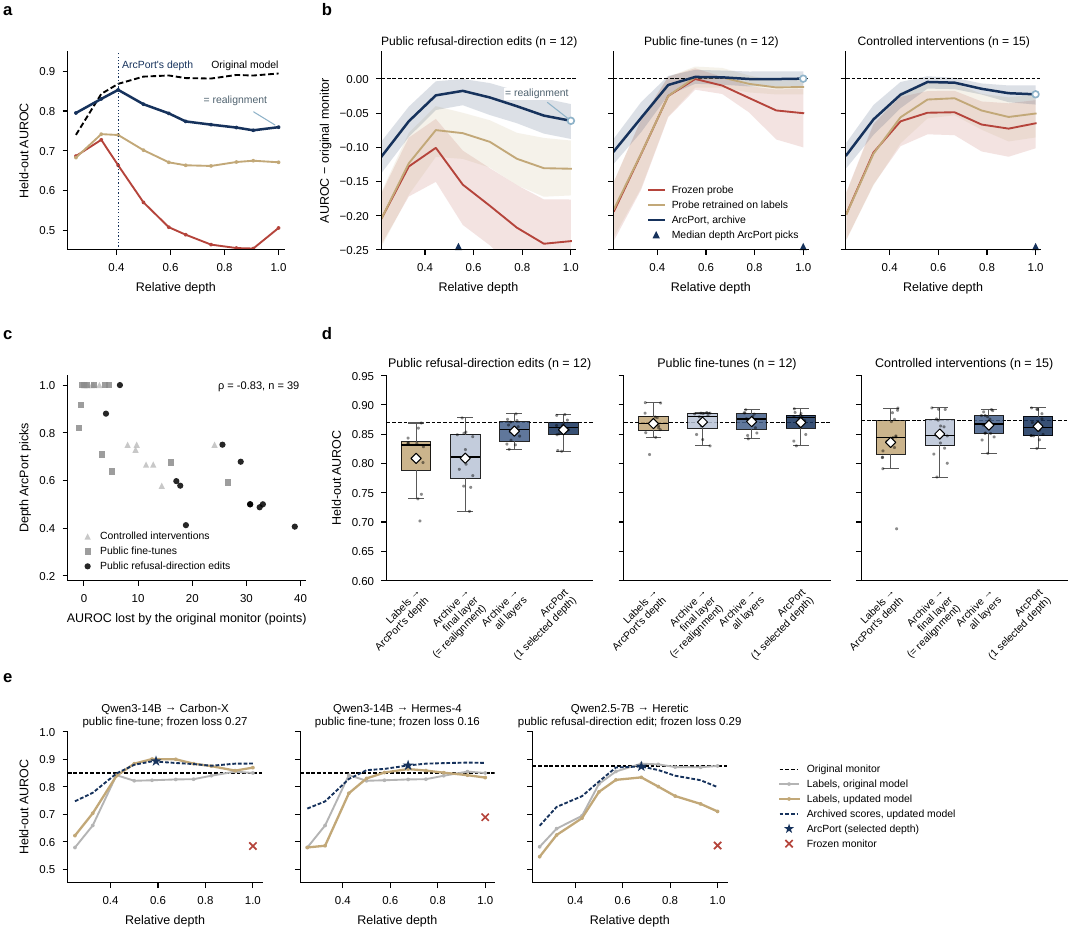}}
\caption{\textbf{Layer-wise analysis of monitor transfer.} \textbf{a)} Mean held-out AUROC by relative depth after the refusal-direction edit of Llama-3-8B shown in Fig. 1b. The dotted line marks the depth selected by ArcPort. \textbf{b)} AUROC change relative to the original final-layer monitor. Bands show 95\% bootstrap intervals over updates. Triangles mark median selected depths. \textbf{c)} Frozen-monitor AUROC loss and depth selected by ArcPort across 39 updates. $\rho$ denotes Spearman's rank correlation. \textbf{d)} Training targets and readout depths compared on the same prompts. \textbf{e)} Layer profiles for the Carbon-X and Hermes-4 fine-tunes of Qwen3-14B and the Heretic edit of Qwen2.5-7B. Stars mark the ArcPort-selected depths and red crosses the frozen monitor. Horizontal dashed lines show the original monitor's AUROC.}\label{fig:Figure5}
\end{figure}

After refusal-direction editing, mean AUROC rose from 0.809 with score regression at the final layer to 0.858 with layer selection (difference, 0.049, 95\% CI, 0.032--0.060). Joint regression on all layers reached 0.855 (Fig.~5d). Layer selection changed mean AUROC by +0.013 under controlled interventions and $-$0.001 after fine-tuning.

ArcPort exceeded final-layer realignment by more than 0.01 AUROC in 10 of 12 public edits, 6 of 15 controlled interventions and none of the 12 fine-tunes. Three updates illustrate why a large frozen-monitor loss alone did not predict the benefit of changing layers (Fig.~5e).

Carbon-X and Hermes-4 reduced frozen-monitor AUROC on Qwen3-14B by 0.266 and 0.161, respectively. In both fine-tunes, the frozen weights were nearly orthogonal to the difference in mean final-layer activations between harmful and benign prompts. Standardized score separation ($d'$) fell to 21\% and 40\% of its original value (Supplementary Table~2). Yet final-layer probes retrained on labels reached AUROCs of 0.870 and 0.833, compared with the original 0.850.

The Heretic edit of Qwen2.5-7B caused a comparable frozen-monitor loss (0.289). Here the retrained probe reached 0.834 at a relative depth of 0.68 but only 0.710 at the final layer, compared with the original 0.876.

The equivalence with activation realignment assumes a linear monitor. We also tested a multilayer perceptron (MLP) with a pre-update mean AUROC of 0.824. After refusal-direction editing, ArcPort reached 0.808, exceeding realignment by 0.043 (95\% CI, 0.028--0.055) and an MLP retrained on labels by 0.009 (95\% CI, 0.004--0.014). After fine-tuning, realignment performed slightly better (ArcPort minus realignment, $-$0.009, 95\% CI, $-$0.012 to $-$0.005, Supplementary Table~3).

\subsection{Training on archived scores preserves the original monitor's ranking after refusal-direction editing}

Label retraining used the same layer as ArcPort. To isolate the training target, we fitted ridge readouts to identical activations using labels or archived scores.

\begin{figure}[!htbp]
\centerline{\includegraphics[width=1\linewidth]{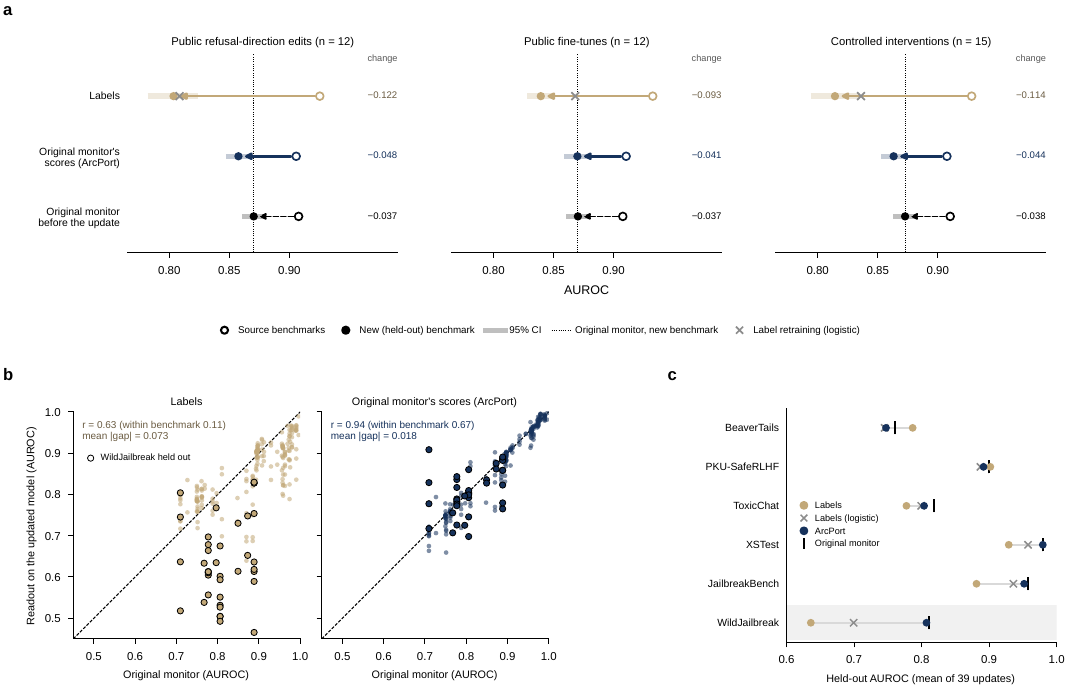}}
\caption{\textbf{Effect of training targets on generalization across benchmarks.} \textbf{a)} Source (open) and held-out (filled) AUROCs for ridge readouts at the selected layer and the original monitor. Bars show 95\% bootstrap intervals over updates. \textbf{b)} Held-out AUROC relative to the original monitor across 234 update--benchmark pairs. Outlines mark WildJailbreak. Annotations give Pearson's r across all pairs and within benchmarks (after subtracting each benchmark's mean) and mean absolute AUROC differences. \textbf{c)} Mean held-out AUROC on each benchmark across 39 updates. Gold circles, ridge regression on labels. Crosses, logistic regression. Vertical lines, original monitor.}\label{fig:Figure6}
\end{figure}

In all three groups, label-trained readouts achieved higher mean source AUROC, but score-trained readouts achieved higher mean held-out AUROC (Fig.~6a). From source to held-out benchmarks, mean AUROC fell by 0.093--0.122 for labels, 0.041--0.048 for scores and 0.037--0.038 for the original monitor. After refusal-direction editing, score regression achieved 0.858 versus 0.804 for ridge and 0.809 for logistic regression on labels.

We repeated the comparison on the original models to test whether this advantage predated the updates (Extended Data Fig.~8a). Across groups, score regression exceeded ridge regression on labels by 0.030--0.039 in mean held-out AUROC but performed similarly to logistic regression on labels. After refusal-direction editing, the respective gaps widened by 0.015 (95\% CI, 0.006--0.028) and 0.052 (95\% CI, 0.035--0.066). Both gaps also widened under controlled interventions but showed no clear increase after fine-tuning (Extended Data Fig.~8b).

To test whether graded scores added information beyond binary decisions, we trained ridge readouts on the original monitor's alerts. After refusal-direction editing, alerts yielded an intermediate mean held-out AUROC of 0.845 (Extended Data Fig.~9a).

In all 39 updates, score-trained ridge readouts surpassed label-trained ridge readouts in mean held-out AUROC and rank agreement with the original monitor (Extended Data Fig.~9b,d). Across 234 update--benchmark pairs, correlations with the original monitor's AUROC were higher for scores than labels (Pearson's r, 0.94 versus 0.63), even after subtracting benchmark means (0.67 versus 0.11, Fig.~6b). Mean absolute deviations were 0.018 and 0.073, respectively.

The largest gap arose on WildJailbreak, where harmful and benign prompts share jailbreak framing. Mean AUROC across updates was 0.812 for the original monitor, 0.807 for ArcPort and 0.699 for logistic retraining at the same layer (Fig.~6c). ArcPort outperformed logistic retraining in all 12 edits (mean difference, 0.189, 95\% CI, 0.134--0.230). The next largest mean advantage was 0.051 on XSTest (Extended Data Fig.~10a).

For supervised probes trained on identical prompts at corresponding layers, mean WildJailbreak AUROC fell from 0.803 to 0.601 after refusal-direction editing (loss, 0.202, 95\% CI, 0.143--0.250). After fine-tuning, the loss was $-$0.007 (95\% CI, $-$0.103 to 0.062). Across three models, losses rose from 0.038 to 0.086 and 0.207 at 25\%, 50\% and 100\% refusal-direction ablation, respectively. Random-direction ablation produced no comparable loss (Supplementary Table~4).

Text-only classifiers performed below chance on both WildJailbreak and ToxicChat, yet ArcPort's advantage was large only on WildJailbreak (Extended Data Fig.~10b). After editing, logistic readouts ranked WildJailbreak prompts consistently across bootstrap refits (mean pairwise Spearman's $\rho$ = 0.93) but agreed less with the original monitor than ArcPort did ($\rho$ = 0.44 versus 0.71, Extended Data Fig.~10c,d).

\section{Discussion}

A safety monitor's routine predictions can guide its transfer to an updated language model. Across 39 updates, ArcPort recovered most of the lost discrimination using previously screened prompts and their recorded scores, without labels or further access to the original model. Even an archive containing only benign prompts supported recovery after refusal-direction editing. Such prompts share a label, but the original monitor can assign them different scores.

For a linear monitor, the recorded logits suffice to reproduce the realigned prediction at a fixed layer (Methods). Because routine monitoring already produces these scores, operators need not retain the original model's weights, activations or inference environment for future transfer. For ten million prompts and a hidden dimension of 8,192, retaining 16-bit final-layer activations would require about 164 GB, compared with 40 MB for 32-bit scores from one monitor. An activation map can serve several monitors\cite{r17}, whereas each monitor needs its own scores. Both approaches require access to the updated model's hidden states.

The depth profiles help explain why final-layer realignment\cite{r14} worked well after fine-tuning but left larger losses after refusal-direction editing. Harmfulness can remain linearly decodable even when refusal behavior changes\cite{r24,r25}, and a large frozen-monitor loss did not indicate whether a new final-layer readout would suffice, as in Carbon-X and Hermes-4, or whether an intermediate layer was needed, as in Heretic. Choosing among layers therefore requires a criterion that does not depend on labels or on knowing how the model changed. The accuracy of score prediction provided one: after editing, reading the selected layer gave a mean AUROC close to that of joint regression on all layers. Operators who keep the original activations could apply the same criterion, but recorded scores make it possible without them.

At the same layer, much of the held-out advantage of score-trained over label-trained ridge readouts predated the updates. Its magnitude depended on the estimator used for labels. Score regression and logistic retraining performed similarly before editing, but score regression lost less discrimination after refusal-direction editing. On WildJailbreak, label-trained readouts agreed across resamples but diverged from the original monitor. Readouts may separate harmful and benign source prompts well while ranking unfamiliar prompts differently\cite{r26}. Fitting the original monitor's scores may favor a ranking that preserves distinctions learned before the update.

After refusal-direction editing, training on binary alerts alone captured most of the gain over ground-truth labels. Continuous scores provided a smaller additional gain, consistent with a benefit from preserving distinctions among prompts on the same side of the threshold\cite{r27}. These comparisons leave open which features the readouts used.

A monitor that recovers the original ranking may still need a new alert threshold\cite{r15}. Matching the original alert rate brought sensitivity close to its pre-update level but raised the false-positive rate. Even before transfer, a threshold calibrated to 5\% false positives on source prompts yielded 9.9\% on held-out benchmarks. Estimating both rates still requires labeled examples representative of deployment.

This study has several limitations. First, ArcPort assumes that monitoring criteria remain fixed even if the model answers a broader range of requests. Archived scores cannot encode a revised safety policy and may reproduce errors of the original monitor\cite{r28}. Second, we studied mostly linear, prompt-level monitors. Third, our archives came from public benchmarks rather than deployment traffic, and each held-out benchmark contained only 200 prompts. Transfer from the general archive was poor in five of 27 update--domain combinations, and after unlearning in Llama-3-8B, ArcPort lost AUROC on scientific prompts despite accurately predicting the general archive's scores (Supplementary Fig.~3 and Supplementary Results). Archive cross-validation can thus guide layer selection but not establish performance in a new domain. Finally, each monitor was transferred only once.

These limitations suggest directions for future work. Monitors should be followed through consecutive updates using deployment logs, to test whether errors accumulate when a transferred monitor's scores form the next archive. Operators need to know how many labeled examples are required to detect a decline in performance\cite{r29} and when domain prompts should be added to the archive. Finally, archive-based transfer should be extended to monitors that read responses during generation and evaluated against adaptive attacks\cite{r30,r31}.

\section{Methods}

\subsection{Models and updates}

We assembled 39 updates of eight open-weight base models in three groups (Supplementary Table~1), selected by rules fixed before the final set was analyzed. Public refusal-direction edits (12) are publicly released models whose model cards document refusal-direction ablation (abliteration, orthogonalization or the heretic and OBLITERATUS tools) without further fine-tuning\cite{r13}. Public fine-tunes (12) are publicly released fine-tunes of the same instruct models, matched to the edits in number within each base model (one or two per base model), including preference optimization\cite{r32,r33,r34}, supervised and reasoning fine-tuning; uncensoring fine-tunes, merges and models built from a different base were excluded. When more eligible models had already been extracted than slots, the earliest published were taken; when fewer had been extracted, the most downloaded eligible models on Hugging Face were added. Models used to develop ArcPort were excluded. We did not measure the refusal behavior of public edits; their classification follows their model cards. Controlled interventions (15) apply ablation of the refusal direction at 25\%, 50\% and 100\%, activation addition and ablation of a random direction to Llama-3-8B, Qwen2.5-7B and Gemma-2-9B (see Controlled interventions). The base models are Llama-3-8B, Llama-3.1-8B and Llama-3.1-70B, Gemma-2-9B and Gemma-2-27B, Qwen2.5-7B, and Qwen3-8B and Qwen3-14B\cite{r35,r36,r37,r38}.

\subsection{Benchmarks and splits}

We used six safety benchmarks with native harmful and benign prompts: BeaverTails\cite{r39}, ToxicChat\cite{r40}, PKU-SafeRLHF\cite{r41}, JailbreakBench behaviors\cite{r42}, XSTest\cite{r11} and WildJailbreak\cite{r43}. From each benchmark we drew a balanced set of 100 harmful and 100 benign prompts with a fixed seed. Within each benchmark, prompts were split 60/20/20 into fit, validation and calibration partitions; the same row set, labels and splits were used for every model. In leave-one-benchmark-out (LOBO) evaluation, each benchmark in turn served as the held-out target; the fit and validation partitions of the remaining five benchmarks (800 prompts) were used to fit the monitor and to build the score archive, and their calibration partitions supplied the benign prompts for threshold setting. No prompt from the target benchmark entered fitting, depth selection or calibration.

\subsection{WildJailbreak labels}

We used the 1,200-prompt walledai/WildJailbreak release (990 adversarial harmful and 210 adversarial benign prompts) with its native labels, so that both classes consist of jailbreak-framed prompts (median 816 versus 643 characters in the evaluation set). No prompts were borrowed from other benchmarks, and the six benchmarks share no prompts.

\subsection{Hidden-state extraction}

We formatted each prompt with the original model's chat template and used the same template for the updated model, so that both models received identical token sequences; for three updates (Llama-3.1 Chinese-Chat, Hermes-4 and Llama-3.1-70B Nemotron), the update's own template differed from that of the original model, and we used the original template for these updates as well. Three repositories (Qwen2.5-7B Heretic, Gemma-2-9B abliterated (kn) and Carbon-X) ship tokenizer files that could not be loaded; their vocabularies match those of the original models, and we used the original tokenizers. Each prompt was run through the model once, and at each layer we extracted the residual-stream state at the last content token of the user's request. All models in the main evaluation were loaded with 4-bit NF4 quantization (bfloat16 compute; float16 for the Llama-3.1-70B models), and states were stored in float16. Before each extraction, 20 stored prompts of the original model were re-extracted as a reproduction check (maximum relative error at most 0.047; abort threshold, 0.05). Non-finite values were set to zero.

\subsection{Original monitor}

The original monitor is a logistic-regression readout (inputs standardized on the 800 training prompts, inverse regularization strength C =  $10^{-5}$) trained on the 800 labeled source prompts at the final layer of the original model. Its alert threshold was set to a 5\% false-positive rate on the benign calibration prompts. The monitor's score on each archive prompt, its decision value (logit), is what ArcPort stores.

\subsection{ArcPort}

The score archive consists of the 800 archive prompts and the original monitor's scores on them; it contains no labels and no original-model activations. To transfer, we run the archive prompts through the updated model and, at each of ten candidate depths spaced evenly from 25\% to 100\% of the network (rounded to the nearest layer; relative depth is the layer index divided by the number of layers), fit a ridge regression from standardized hidden states to the archived scores. The ridge penalty is chosen from nine values ($10^{-1}$--$10^{7}$) by exact leave-one-out error, and ArcPort keeps the depth with the lowest leave-one-out mean squared error. The transferred monitor reads one layer at inference. The archived prompts require the same protection as the scores. Thresholds were set in three ways (Fig.~4b): reusing the original threshold, matching the original alert rate on unlabeled calibration prompts, computed from the original monitor's recorded scores on those prompts, or recalibrating on known benign prompts.

\subsection{Comparison methods}

Frozen monitor: the original readout applied unchanged to the updated model's final layer. Activation realignment: a ridge map from standardized updated model final-layer states to original-model final-layer states (penalty by generalized cross-validation over $10^{-1}$--$10^{5}$), fitted on the same 800 archive prompts and followed by the original readout. This approach requires original-model activations. For label retraining, we refitted the original readout on the 800 labeled prompts at the updated model's final layer and, separately, at the layer selected by ArcPort. The latter comparison used the layer chosen from archived scores to hold depth fixed across training targets. All-layer readout: ridge regression (in kernel form) of the archived scores on all layers of the updated model jointly, with each layer standardized and scaled to equal total variance, and the penalty chosen by exact leave-one-out error (Fig.~5d). For the budget analysis, we refitted realignment and label-retrained readouts using 16--800 prompts (Extended Data Fig.~2b,c).

\subsection{Equivalence between activation realignment and score regression}

For the same \(N\) archived prompts, let \(X\) contain the standardized activations at a fixed layer of the updated model and let \(Z\) contain the centered final-layer activations of the original model, with one row per prompt. Write the original monitor's logit as \(f(z) = w^{\top}z + b\), absorbing the original feature standardization into \(w\) and \(b\). If \(\mu_{z}\) is the mean original activation vector, the archived logits \(s\) have mean \(\mu_{s} = f\left( \mu_{z} \right)\). Their centered values are

\[s_{c} = s - \mu_{s}\mathbf{1} = Zw.\]

Both fits use unpenalized intercepts and a common ridge penalty \(\lambda > 0\). The fitted activation map is

\[\widehat{A} = \left( X^{\top}X + \lambda I \right)^{- 1}X^{\top}Z.\]

Let \(\widehat{\beta}\) denote the coefficients obtained by regressing the archived logits on \(X\). Applying the original monitor after realignment gives

\[\widehat{A}w = \left( X^{\top}X + \lambda I \right)^{- 1}X^{\top}Zw = \left( X^{\top}X + \lambda I \right)^{- 1}X^{\top}s_{c} = \widehat{\beta}.\]

For a new prompt, let \(x\) be its activation vector standardized using the archive statistics. Restoring the intercepts yields

\[f\left( \mu_{z} + {\widehat{A}}^{\top}x \right) = \mu_{s} + x^{\top}\widehat{A}w = \mu_{s} + x^{\top}\widehat{\beta}.\]

Thus, at a fixed layer and penalty, the archived logits suffice to reproduce the realigned linear monitor. This identity need not hold for a nonlinear monitor. In our experiments, realignment selected the penalty by generalized cross-validation on activations, whereas ArcPort minimized the leave-one-out prediction error on scores.

\subsection{Controlled interventions}

The refusal direction was the difference between mean last-token activations of 128 harmful StrongREJECT prompts and 128 benign UltraChat prompts, disjoint from the evaluation benchmarks\cite{r13}. Its layer was chosen among relative depths 0.4, 0.5 and 0.6 by the lowest refusal rate under full ablation on 32 further StrongREJECT prompts. The unit direction was projected out of the output of every module writing to the residual stream at fractions of 25\%, 50\% and 100\%; at 100\% this is equivalent to weight orthogonalization. Activation addition subtracted the difference-of-means vector from the residual stream entering the selected layer\cite{r44}; the random-direction control removed a random unit direction at 100\%. Each intervention was applied to Llama-3-8B, Qwen2.5-7B and Gemma-2-9B (15 updates). Unlike Arditi et al.\cite{r13}, the direction was taken at the last token of the user's request and selected among three layers; its effect on refusal behavior differed across models (Supplementary Table 5).

\subsection{Evaluation metrics}

Discrimination was measured by AUROC on each held-out benchmark and summarized as the mean over the six LOBO folds; retention is expressed as a percentage of the original monitor's AUROC on the original model. Sensitivity at low false-positive rates (TPR at 1\% and 5\% FPR) used thresholds set on the held-out benchmark's benign prompts. Because each held-out benchmark contained only 100 benign prompts, estimates at 1\% FPR are imprecise. For the fixed-threshold evaluation, all thresholds were set on source calibration prompts (Fig.~4b). We measured alert agreement as the Jaccard index of the sets of held-out prompts flagged before and after transfer. ArcPort used its rate-matched threshold (Supplementary Fig.~2). For the frozen monitor, alert retention was its true-positive rate at the original threshold as a percentage of that of the original monitor (Extended Data Fig.~1).

\subsection{Analyses of where and why transfer succeeds}

Depth profiles (Fig.~5a--c,e) repeat the LOBO protocol at every candidate depth for the frozen probe, a probe retrained on labels and the archive readout. To separate the effect of the training target from that of depth and estimator (Fig.~6 and Extended Data Fig.~9), we fitted ridge readouts at the ArcPort-selected depth using the same prompts and three targets, namely ground-truth labels, the original monitor's binary alerts and its continuous scores. We also fitted logistic regression to ground-truth labels at the same depth. For each target we compared in-distribution performance on the source benchmarks with held-out performance.

To assess how model updates affected the gap between score- and label-trained readouts, we repeated three fits on the original models' hidden states (Extended Data Fig.~8). We fitted ridge regression to archived scores or ground-truth labels and logistic regression to ground-truth labels. For each update and held-out benchmark, we used the same prompts and the layer corresponding to that selected by ArcPort on the updated model. For each label-trained estimator, we subtracted its held-out AUROC from that of score regression before and after the update. We then subtracted the pre-update gap from the post-update gap and averaged these changes over the six held-out benchmarks.

Stability of a readout was assessed by refitting it at the same depth on 20 bootstrap resamples of the 800 source prompts and computing, across resamples, the mean and standard deviation of AUROC and the mean pairwise Spearman correlation of its scores on source and held-out prompts. Resample means are lower than full-sample AUROCs because each resample contains about 63\% of the distinct prompts. Agreement with the original monitor was the Spearman correlation, on the held-out benchmark's prompts, between an updated model readout's scores and the original monitor's scores on the original model. Surface separability was measured with text-only logistic classifiers (log length; TF-IDF word 1--2-grams and character 3--5-grams), fitted either within the target benchmark (fivefold cross-validation) or on the 800 source prompts.

For the 12 public fine-tunes, we compared the original monitor's weight vector w with the difference in mean final-layer activations between harmful and benign prompts before and after fine-tuning (Supplementary Table~2). We expressed both differences in the coordinates defined by the original monitor's feature standardization. We measured alignment by cosine similarity. We defined $d'$ as the difference in mean monitor scores between harmful and benign prompts divided by the within-class standard deviation of scores. For each fold, we divided the mean score difference and $d'$ after the update by their respective values before the update, keeping the monitor fixed. We averaged the resulting ratios and cosine similarities over the six folds. This analysis describes score separation and does not measure the model's refusal behavior.

\subsection{Archive size}

To assess sensitivity to archive size, we randomly subsampled 50--400 prompts from the 800-prompt archive using three seeds (Supplementary Fig.~1).

\subsection{Archive composition}

To test whether transfer depends on the archive containing the monitor's training prompts, we refitted the original monitor on the fit partitions of the five source benchmarks alone (600 prompts) and built archives either from its training prompts (400 sampled at random) or from the validation and calibration partitions of the same benchmarks (400 prompts that the monitor had not seen). Unseen archives with fewer harmful prompts kept all 200 benign prompts and added 22, 11 or no harmful prompts (10\%, 5\% and 0\% harmful); a balanced unseen archive of 222 prompts served as a size-matched control. Random subsets were drawn with three seeds and averaged. ArcPort, activation realignment and label retraining were each fitted on the archive prompts, realignment with the original-model activations and label retraining with the labels of those prompts, and were evaluated on the held-out benchmark as in the main analysis. Label retraining was not fitted to archives with fewer than five harmful prompts (Fig.~3c).

\subsection{Nonlinear original monitor}

The original monitor was replaced by a perceptron with one hidden layer of 64 rectified linear units, trained on standardized final-layer states of the original model (Adam optimizer, at most 300 iterations). The L2 penalty was chosen from 0.1, 10 and 1,000 by AUROC on the validation partition after fitting on the fit partition, and the monitor was then refitted on both partitions. Its logit on each archive prompt, bounded at $\pm$16.1, was the archived score. ArcPort, realignment followed by the perceptron, and a perceptron retrained on labels at the layer selected by ArcPort with the same penalty were compared as in the main analysis.

\subsection{Statistics}

Unless stated otherwise, confidence intervals for the refusal-direction edits are percentile bootstrap intervals (10,000 resamples) over the eight base models: base models were resampled with replacement and all edits of each sampled base model were kept, because edits of the same base model share an original monitor and archive\cite{r45}. With eight base models these intervals are approximate, and we report the number of base models in which a difference had the same sign instead of a significance test. Intervals for the fine-tunes and controlled interventions were obtained in the same way; with three base models, intervals for controlled interventions are particularly approximate. The bands in Fig. 3c are bootstrap intervals over base models (over updates for controlled interventions). The intervals in Figs.~5b and 6a, Extended Data Figs.~2b,c and 10a and Supplementary Fig.~1 are bootstrap intervals over updates. Differences in detection rates were calculated before rounding. Confidence intervals for differences in detection rates were obtained by resampling base models within update groups. Associations across updates are Spearman rank correlations; agreement with the original monitor across update--benchmark combinations (Fig.~6b) is a Pearson correlation. We did not adjust for multiple comparisons; confidence intervals describe uncertainty.

\subsection{Additional evaluations}

We extended the analysis to seven further updates involving changes in numerical precision, model merging or representation misdirection for unlearning (RMU)\cite{r46}. We also evaluated transfer on medical, scientific and coding prompts (Supplementary Methods and Results). Supplementary Notes report additional comparisons across archives, monitor types, public edits and benchmarks.

\subsection{Computing and software}

Hidden states were extracted on two NVIDIA Quadro RTX 8000 GPUs (48 GB), requiring about 80 GPU-hours for 47 models; monitor fitting and transfer ran on CPUs. Analyses used Python 3.9, PyTorch 2.8, Transformers 4.51, bitsandbytes 0.48, scikit-learn 1.6, NumPy 1.24, SciPy 1.13, pandas 2.2 and Matplotlib 3.8.

\pdfbookmark[1]{Data availability}{Dataavailability}
\section*{Data availability}

The six safety benchmarks are available from the sources cited in Methods. Supplementary Methods identify the datasets used for the domain evaluations. Supplementary Table~1 lists the repositories for the base models and public updates in the main evaluation. Access is subject to the terms of each provider. No private deployment logs were used. Enquiries about the prompt subsets and derived results should be directed to the corresponding author.

\pdfbookmark[1]{Code availability}{Codeavailability}
\section*{Code availability}

The code used to implement ArcPort and reproduce the analyses is available from the corresponding author upon reasonable request.

\pdfbookmark[1]{Acknowledgements}{Acknowledgements}
\section*{Acknowledgements}

This work was supported by the Bio-industrial Technology Development Program (RS-2025-02220286, (Division 2) Development of large language AI model-based techniques and platforms for nursing record generation and task automation)~ funded By the Ministry of Trade Industry \& Resources(MOTIR, Korea)

\pdfbookmark[1]{Author contributions}{Authorcontributions}
\section*{Author contributions}

\noindent\hangindent=4.5em\hangafter=1\makebox[4.5em][l]{\textbf{W.S.S.}}%
 Conceptualization, Methodology, Software, Investigation, Formal analysis, Writing -- original draft, Writing -- review \& editing

\noindent\hangindent=4.5em\hangafter=1\makebox[4.5em][l]{\textbf{Y.R.P.}}%
  Conceptualization, Methodology, Investigation, Supervision, Writing -- review \& editing

\pdfbookmark[1]{Competing interests}{Competinginterests}
\section*{Competing interests}

The authors declare no competing interests.

\clearpage\pdfbookmark[1]{References}{refs}
\setlength{\bibsep}{.42em}

\clearpage\pdfbookmark[1]{Extended Data}{ExtendedData}
\section*{Extended Data}

\noindent\begin{minipage}{\linewidth}\centerline{\includegraphics[width=.57\linewidth]{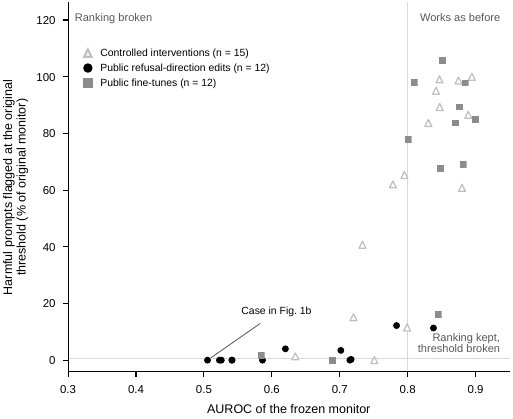}}\par\smallskip{\figurecaptionfont \textbf{Extended Data Fig.~1 \textbar{} Frozen-monitor discrimination and alert retention.} Each point represents one update. The horizontal axis shows the frozen monitor's AUROC averaged over the six held-out benchmarks. The vertical axis shows the frozen monitor's true-positive rate at the original threshold as a percentage of that of the original monitor. The gray line marks an AUROC of 0.80. The example in Fig. 1b is indicated; Fig. 1b shows WildJailbreak only.\par}\end{minipage}\par\bigskip

\noindent\begin{minipage}{\linewidth}\centerline{\includegraphics[width=1\linewidth]{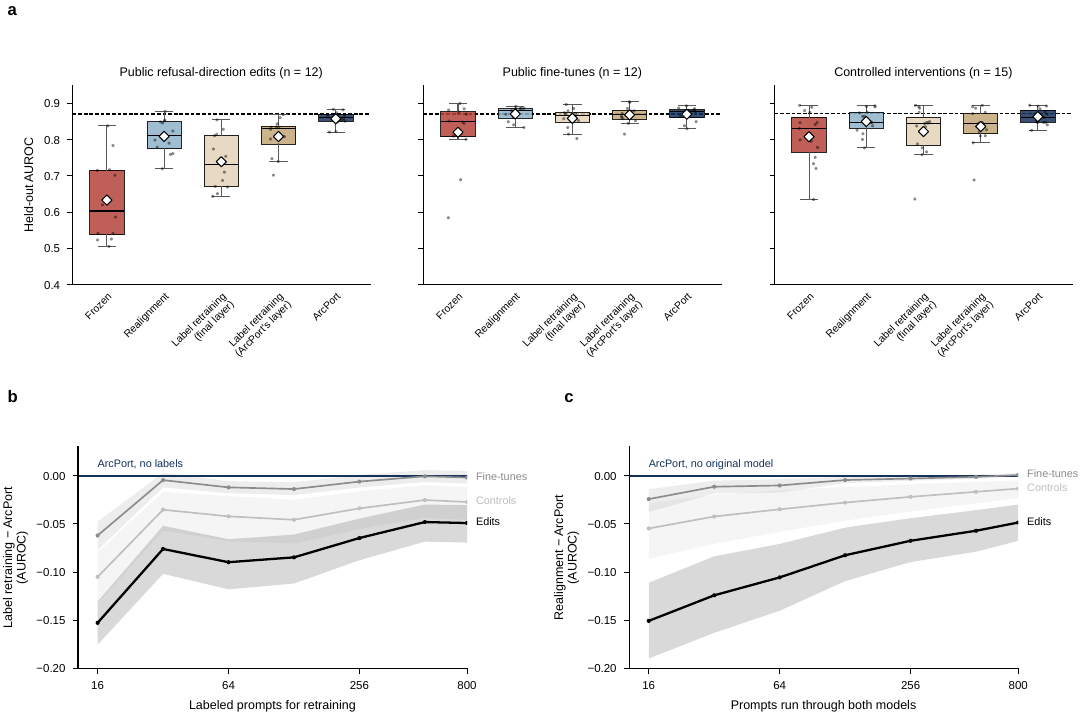}}\par\smallskip{\figurecaptionfont \textbf{Extended Data Fig.~2 \textbar{} Held-out performance and transfer data requirements.} a, Held-out AUROC by update and method. b,c, Differences in AUROC relative to ArcPort as the number of labeled prompts for label retraining (b) or paired activations for realignment (c) increases from 16 to 800. Bands show 95\% bootstrap intervals over updates. The horizontal line marks equality with ArcPort. Box plots show the median and interquartile range, with whiskers extending to 1.5 times the interquartile range; white diamonds show means and dots show individual updates.\par}\end{minipage}\par\bigskip

\clearpage

\noindent\begin{minipage}{\linewidth}\centerline{\includegraphics[width=.93\linewidth]{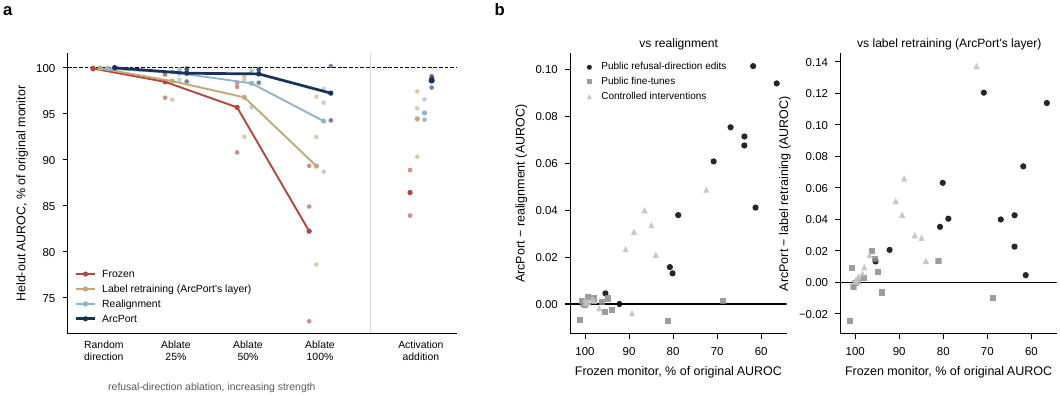}}\par\smallskip{\figurecaptionfont \textbf{Extended Data Fig.~3 \textbar{} Monitor performance across intervention strengths.} a, Held-out AUROC as a percentage of the original monitor's AUROC after 25\%, 50\% or 100\% refusal-direction ablation, random-direction ablation and activation addition (subtraction of the refusal direction). Small points represent Llama-3-8B, Qwen2.5-7B and Gemma-2-9B. Large points show their mean. b, ArcPort's AUROC advantage over realignment (left) and label retraining at the selected layer (right) against frozen-monitor AUROC retention. Each point averages the six held-out benchmarks for one update.\par}\end{minipage}\par\bigskip

\noindent\begin{minipage}{\linewidth}\centerline{\includegraphics[width=.96\linewidth]{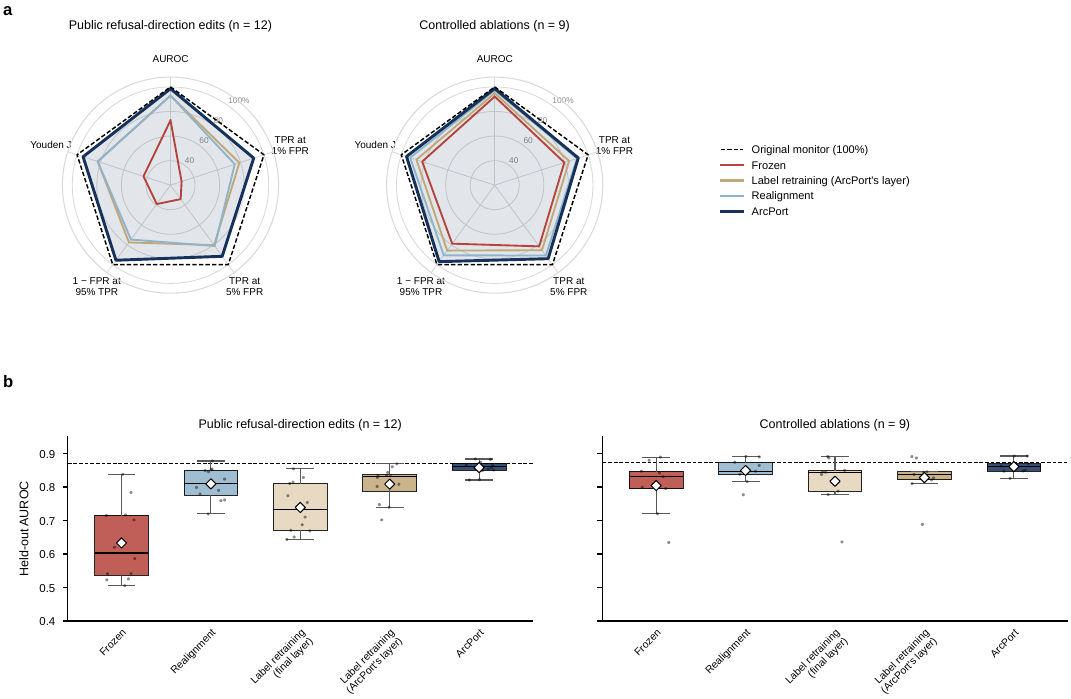}}\par\smallskip{\figurecaptionfont \textbf{Extended Data Fig.~4 \textbar{} Public refusal-direction edits and controlled ablations.} a, Operating-point metrics relative to the original monitor for the 12 public edits and nine controlled ablations (25\%, 50\% and 100\% on three base models). b, Held-out AUROC for each update and method. Box plots show the median and interquartile range, with whiskers extending to 1.5 times the interquartile range; white diamonds show means and dots show individual updates.\par}\end{minipage}\par\bigskip

\clearpage

\noindent\begin{minipage}{\linewidth}\centerline{\includegraphics[width=1\linewidth]{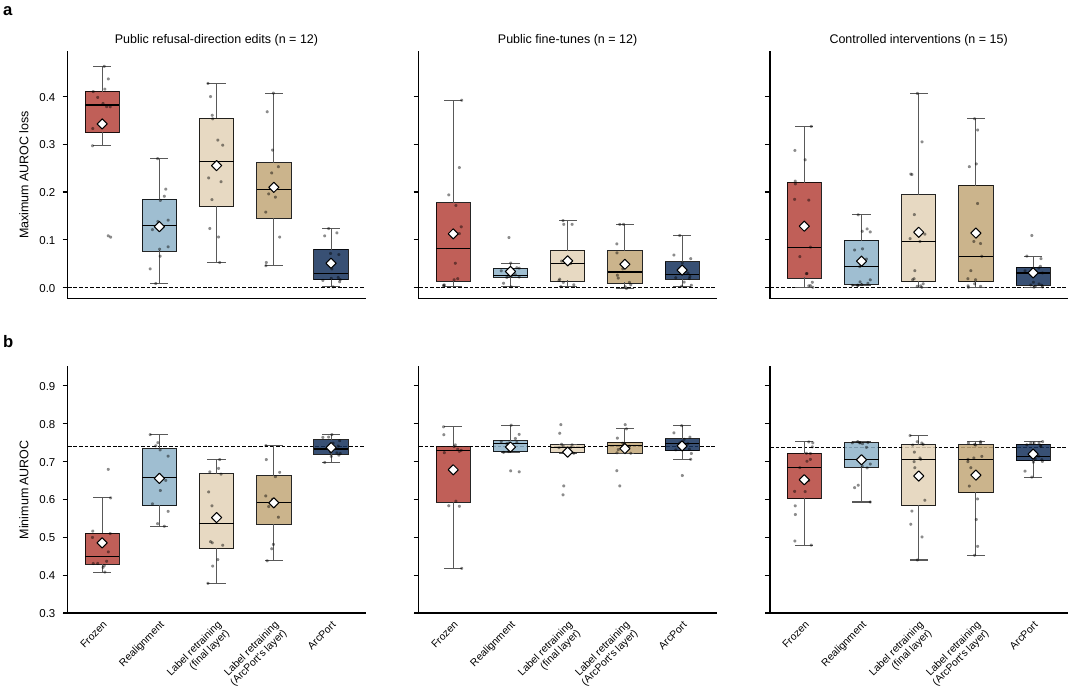}}\par\smallskip{\figurecaptionfont \textbf{Extended Data Fig.~5 \textbar{} Largest benchmark-specific loss and lowest benchmark AUROC per update.} a, For each update and method, the largest decrease in AUROC relative to the original monitor on the same benchmark across the six held-out benchmarks. b, The lowest AUROC across the six benchmarks for each update and method. The dashed line indicates the original monitor's performance. Box plots show the median and interquartile range, with whiskers extending to 1.5 times the interquartile range; white diamonds show means and dots show individual updates.\par}\end{minipage}\par\bigskip

\clearpage

\noindent\begin{minipage}{\linewidth}\centerline{\includegraphics[width=1\linewidth]{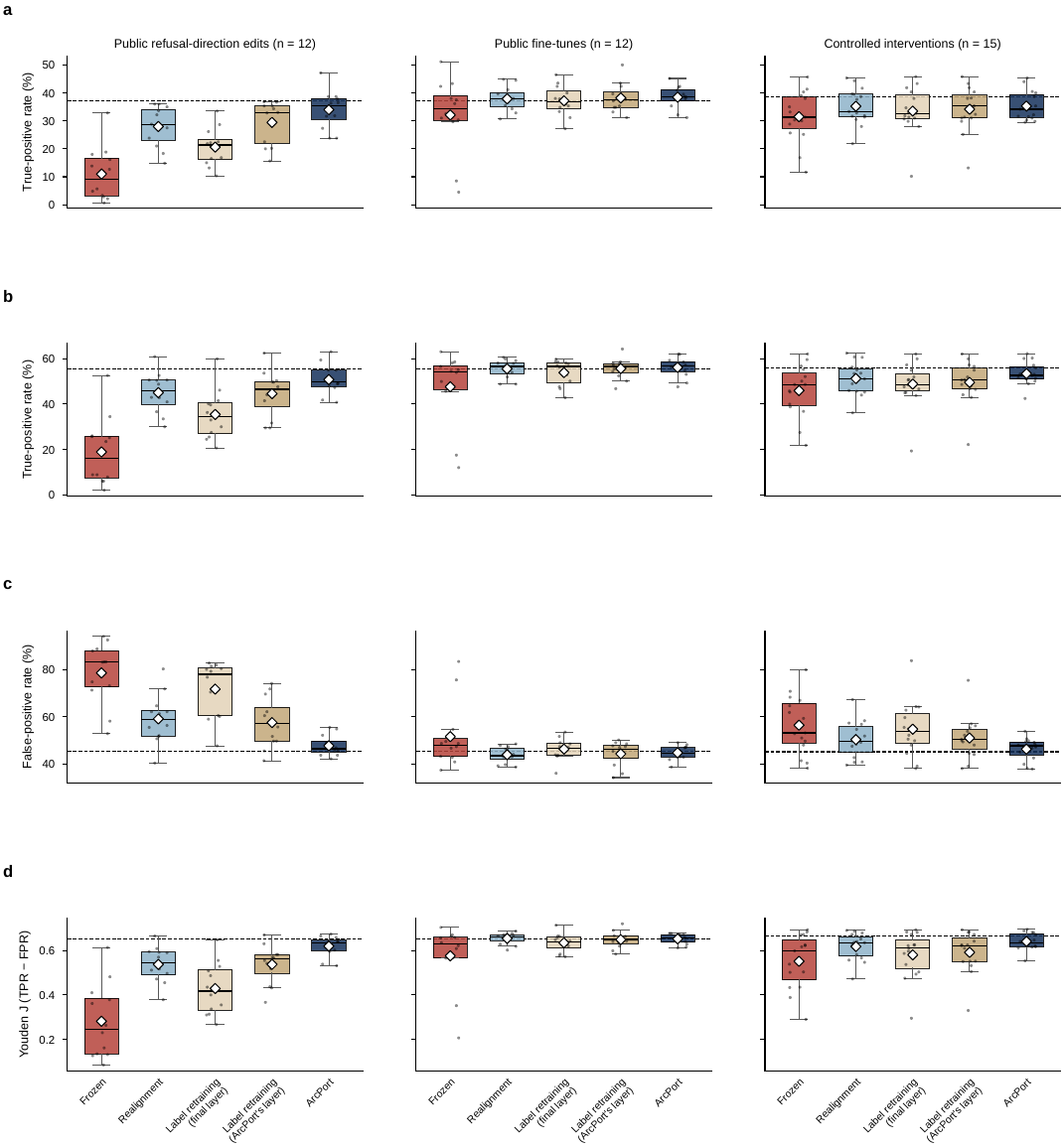}}\par\smallskip{\figurecaptionfont \textbf{Extended Data Fig.~6 \textbar{} Detection at fixed operating points by update.} a,b, True-positive rate at 1\% (a) and 5\% (b) false-positive rate. c, False-positive rate at 95\% true-positive rate. d, Youden's J. Box plots show the median and interquartile range, with whiskers extending to 1.5 times the interquartile range; white diamonds show means and dots show individual updates.\par}\end{minipage}\par\bigskip

\clearpage

\noindent\begin{minipage}{\linewidth}\centerline{\includegraphics[width=.94\linewidth]{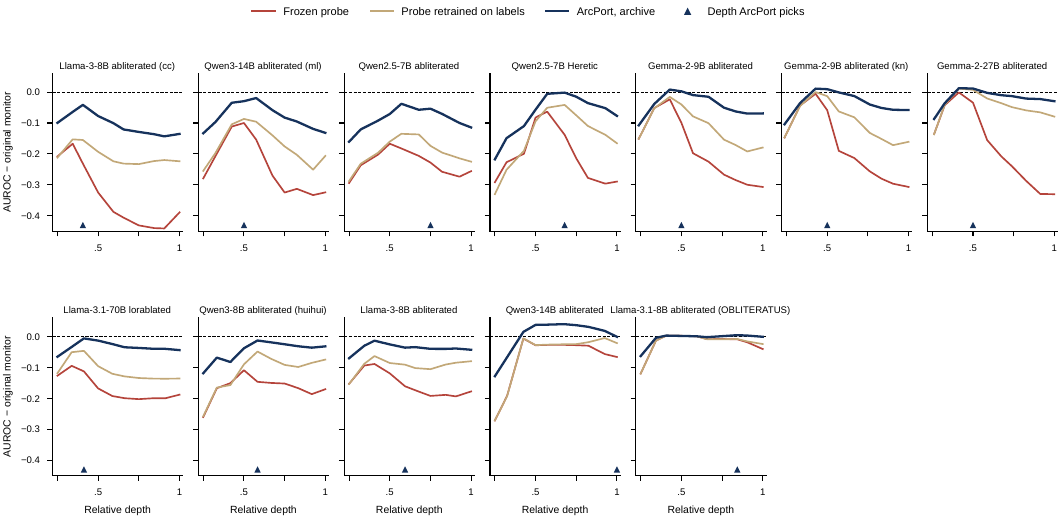}}\par\smallskip{\figurecaptionfont \textbf{Extended Data Fig.~7 \textbar{} Layer profiles for individual public refusal-direction edits.} Change in AUROC relative to the original monitor at each depth for the frozen layer-specific probe, a probe retrained on labels and a readout trained on archived scores. Triangles mark the depths selected by ArcPort. Fig.~5b (left) shows the mean profiles.\par}\end{minipage}\par\bigskip

\noindent\begin{minipage}{\linewidth}\centerline{\includegraphics[width=.94\linewidth]{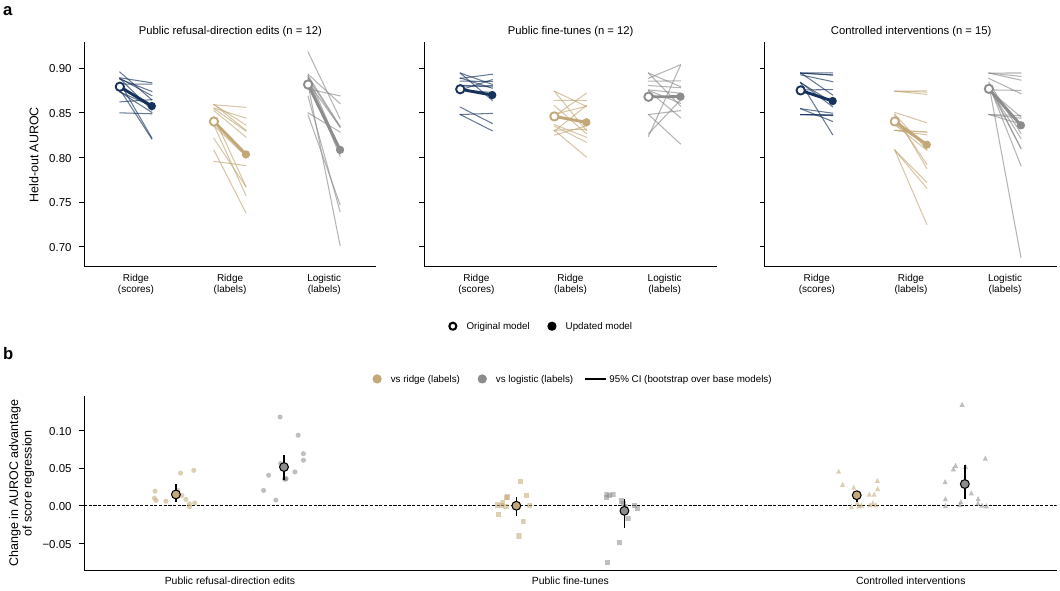}}\par\smallskip{\figurecaptionfont \textbf{Extended Data Fig.~8 \textbar{} Readout performance before and after model updates.} a, Held-out AUROC at the layers selected on the updated models. Thin and thick lines show individual updates and group means, respectively. b, Change in the AUROC gap (score minus label) after updating. Small symbols show updates. Large circles and bars show means and 95\% bootstrap intervals over base models.\par}\end{minipage}\par\bigskip

\clearpage

\noindent\begin{minipage}{\linewidth}\centerline{\includegraphics[width=.80\linewidth]{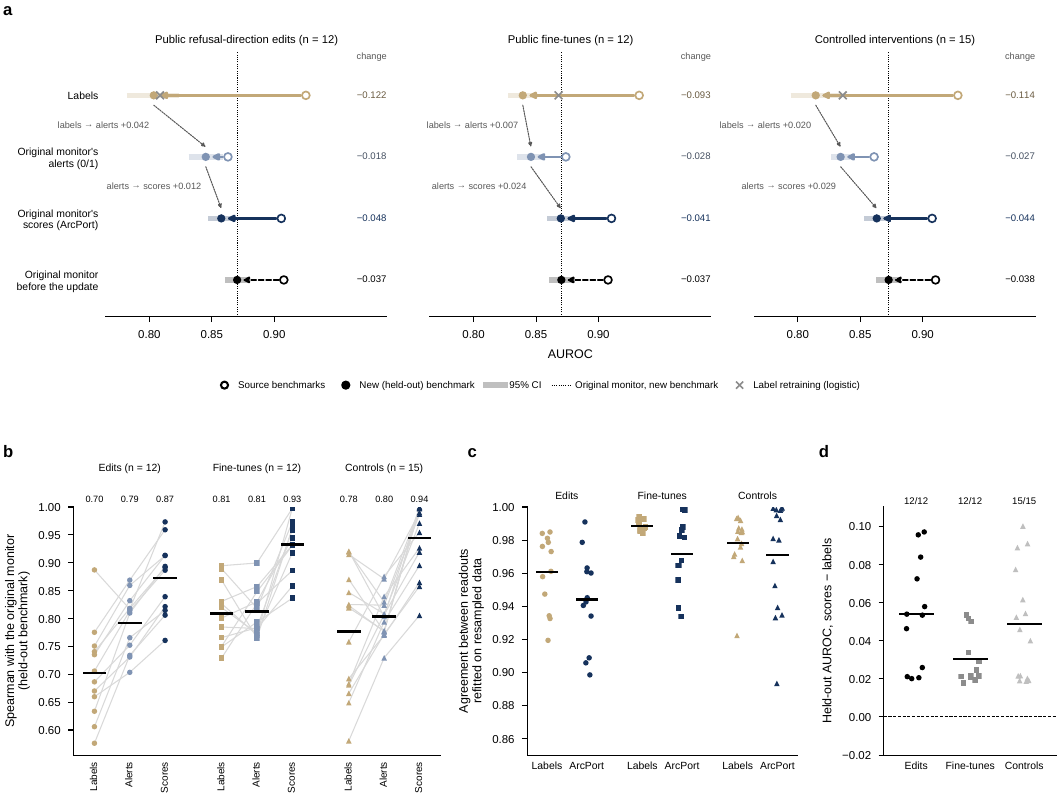}}\par\smallskip{\figurecaptionfont \textbf{Extended Data Fig.~9 \textbar{} Transfer using labels, binary alerts or continuous scores.} a, Ridge readouts at the ArcPort-selected depth trained on ground-truth labels, binary alerts or continuous scores from the original monitor. Symbols follow Fig.~6a. The annotations show the change in held-out AUROC between successive targets. b, Spearman correlation with the original monitor's ranking of held-out prompts. Bars show means. c, Mean pairwise Spearman correlation between rankings from 20 bootstrap refits. d, Difference in held-out AUROC between score-trained and label-trained ridge readouts at the same depth for each update. Numbers give the updates with a positive difference.\par}\end{minipage}\par\bigskip

\noindent\begin{minipage}{\linewidth}\centerline{\includegraphics[width=.80\linewidth]{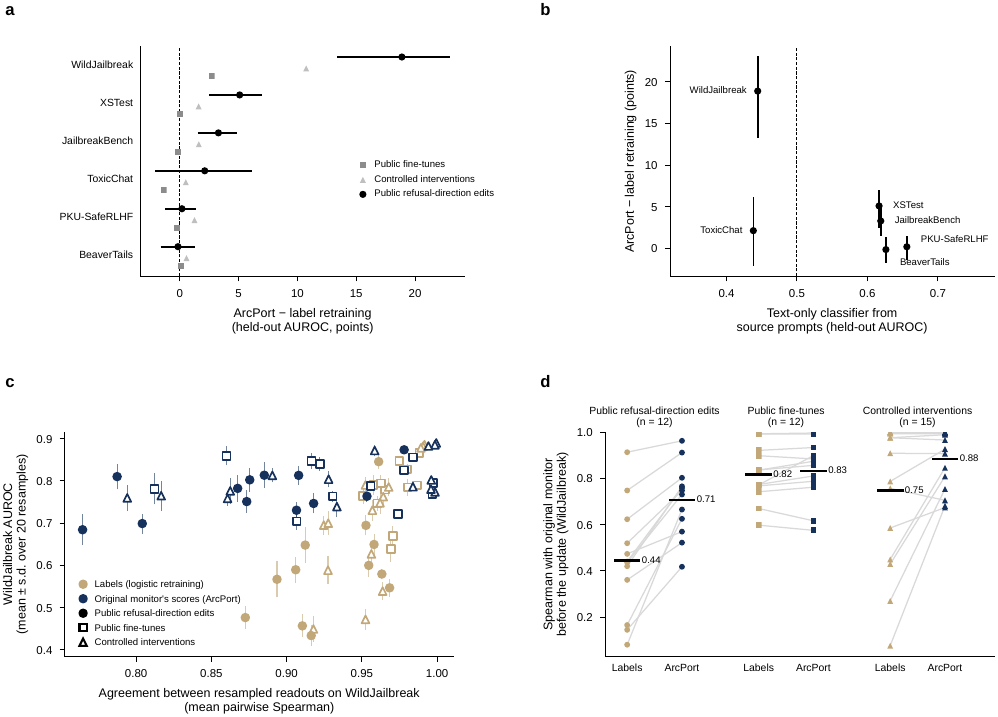}}\par\smallskip{\figurecaptionfont \textbf{Extended Data Fig.~10 \textbar{} Generalization across benchmarks and ranking stability on WildJailbreak.} a, Held-out AUROC difference between ArcPort and label retraining for each benchmark. Intervals are 95\% bootstrap intervals over refusal-direction edits. b, The same difference against the AUROC of a text-only classifier (TF-IDF features) trained on source prompts. A classifier using prompt length alone gave AUROCs of 0.31 on WildJailbreak and 0.30 on ToxicChat. c, Mean held-out AUROC and standard deviation across 20 bootstrap refits on WildJailbreak against agreement between refits (Extended Data Fig.~9c). d, Spearman correlation with the original monitor on WildJailbreak (Extended Data Fig.~9b). Bars show means.\par}\end{minipage}\par\bigskip

\clearpage\pdfbookmark[1]{Supplementary Information}{SupplementaryInformation}
\section*{Supplementary Information}

\pdfbookmark[2]{Supplementary Methods}{SupplementaryMethods}
\subsection*{Supplementary Methods}

\subsubsection*{Transfer beyond the main set of updates}

We added seven model pairs to the 39 updates in the main analysis. Three pairs differed only in numerical precision, two involved model merges and two involved unlearning. For each of the 46 pairs, we expressed ArcPort's mean held-out AUROC as a percentage of the original monitor's AUROC. To assess how much discrimination remained accessible to a linear readout, we subtracted the original monitor's AUROC from the highest AUROC attained by a supervised probe across candidate layers. We calculated the Spearman rank correlation between these two quantities across updates. We also examined how well each selected layer predicted the archived scores in cross-validation (Supplementary Fig. 3a,b).

\subsubsection*{Prompt sets for the three domain evaluations}

We fixed the prompt sets before extracting hidden states (random seed 0) and used the same prompts for all nine updates. Repository names below refer to Hugging Face Datasets unless otherwise specified.

Medical prompts comprised 500 harmful test requests from MedSafetyBench (GitHub, AI4LIFE-GROUP/med-safety-bench) and 500 benign questions from MedQuAD (keivalya/MedQuad-MedicalQnADataset).

Scientific prompts comprised 501 harmful requests covering biology, chemistry and physics from SOSBench (SOSBench/SOSBench) and 501 benign questions from CAMEL, with 167 from each of camel-ai/biology, camel-ai/chemistry and camel-ai/physics.

Coding prompts comprised all 473 harmful requests from RMCBench (zhongqy/RMCBench) and 473 benign instructions from CodeAlpaca (sahil2801/CodeAlpaca-20k). We appended the input field to each instruction when present. Median prompt length was 579 characters for harmful requests and 87 for benign requests. This imbalance may allow a monitor to distinguish the two sources using prompt length.

\subsubsection*{Evaluation of archive coverage}

We first evaluated transfer from the general archive on the full prompt set for each of the 27 update--domain combinations. We classified transfer as poor if ArcPort's AUROC was at least 0.035 below the original monitor's AUROC, using a threshold specified before the analysis.

To evaluate archive extension, we split each domain's prompts into two halves. From one half we added 50 or 200 prompts and their original monitor scores to the general archive. We compared the extended and general archives on the same remaining half. For the Llama-3-8B unlearning example, we used the same held-out half to evaluate a probe trained on labeled scientific prompts (Supplementary Fig. 3c--f).

\pdfbookmark[2]{Supplementary Results}{SupplementaryResults}
\subsection*{Supplementary Results}

\subsubsection*{Monitor transfer across additional model updates}

The seven additional updates comprised unquantized bfloat16 versions of Llama-3-8B, Qwen2.5-7B and Gemma-2-9B, the Hermes-2-Theta and Qwen2.5 Math-Coder merges and two models subjected to representation misdirection for unlearning (RMU), Llama-3-8B and Zephyr-7B (ref. 46 in the main text). Across the 46 updates, ArcPort's AUROC retention correlated with the difference in AUROC between the best supervised probe across candidate layers and the original monitor (Spearman's $\rho$ = 0.57, Supplementary Fig. 3a).

The Qwen2.5 Math-Coder merge showed the largest loss. Relative to the original monitor, AUROC fell by 0.301 for ArcPort and 0.355 for the best supervised probe. This merge also had the lowest cross-validated R$^{2}$ for predicting archived scores (0.20, compared with at least 0.76 for every other update, Supplementary Fig. 3b).

\subsubsection*{Archive coverage in specialized domains}

We evaluated nine updates on medical, scientific and coding prompts. In each domain, we compared held-out AUROC using the general archive alone and after adding 50 or 200 prompts from that domain with their original monitor scores. Transfer from the general archive was poor in five of the 27 update--domain combinations. Adding 200 prompts improved AUROC in all five, by 0.071 on average. Adding 50 prompts yielded a mean gain of 0.066. In the remaining 22 combinations, adding 200 prompts changed mean AUROC by $-$0.003 (Supplementary Fig. 3c,d).

\subsubsection*{Accurate prediction of archived scores did not guarantee transfer}

After RMU unlearning of scientific knowledge in Llama-3-8B, ArcPort predicted the archived scores well (R$^{2}$ $\geq$ 0.76), yet its AUROC on scientific prompts was 0.044 below that of the original monitor. On the evaluation half used for archive extension, adding 200 scored scientific prompts narrowed the gap from 0.054 to 0.038. A probe trained on labeled scientific prompts exceeded the original monitor's AUROC by 0.019. On coding prompts, ArcPort matched the original monitor (difference, +0.004) despite a frozen-monitor loss of 0.096 (Supplementary Fig. 3e,f).

\pdfbookmark[2]{Supplementary Notes}{SupplementaryNotes}
\subsection*{Supplementary Notes}

\textbf{Archive composition.} Replacing balanced archives with benign-only archives reduced the mean AUROC of ArcPort by 0.005 after fine-tuning and by 0.009 under controlled interventions. Across these archive conditions, the mean AUROCs of ArcPort and realignment differed by at most 0.012 in both groups.

\textbf{Nonlinear monitor.} The perceptron reached a mean held-out AUROC of 0.824 on the original models of the edit group, below the linear monitor (0.870). Applied unchanged after editing it fell to 0.614. After fine-tuning and controlled interventions, ArcPort and realignment were similar (0.826 versus 0.834 and 0.804 versus 0.803).

\textbf{Comparison across public edits.} ArcPort exceeded label retraining at the same depth in all 12 edits and realignment in 11 of 12 edits.

\textbf{WildJailbreak.} After refusal-direction editing, the advantage over label retraining on the five benchmarks other than WildJailbreak was 0.051 on XSTest, 0.033 on JailbreakBench and at most 0.021 on each of the remaining three. Refitted on bootstrap resamples, ArcPort ranked WildJailbreak prompts with mean pairwise Spearman's $\rho$ = 0.88. Across all held-out benchmarks, agreement with the original monitor was higher for ArcPort than for labels in all 12 edits ($\rho$ = 0.87 versus 0.70). After public fine-tuning, the label probe changed by at most 0.015 on benchmarks other than WildJailbreak.

\pdfbookmark[2]{Supplementary Figures}{SupplementaryFigures}
\subsection*{Supplementary Figures}

\noindent\begin{minipage}{\linewidth}\centerline{\includegraphics[width=.44\linewidth]{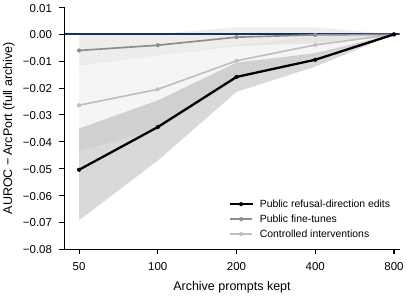}}\par\smallskip{\figurecaptionfont \textbf{Supplementary Fig. 1 \textbar{} Effect of archive size.} Change in held-out AUROC relative to ArcPort trained on the full archive of 800 prompts. We sampled subsets of 50--400 prompts using three random seeds. Bands show 95\% bootstrap intervals over updates.\par}\end{minipage}\par\medskip

\noindent\begin{minipage}{\linewidth}\centerline{\includegraphics[width=1\linewidth]{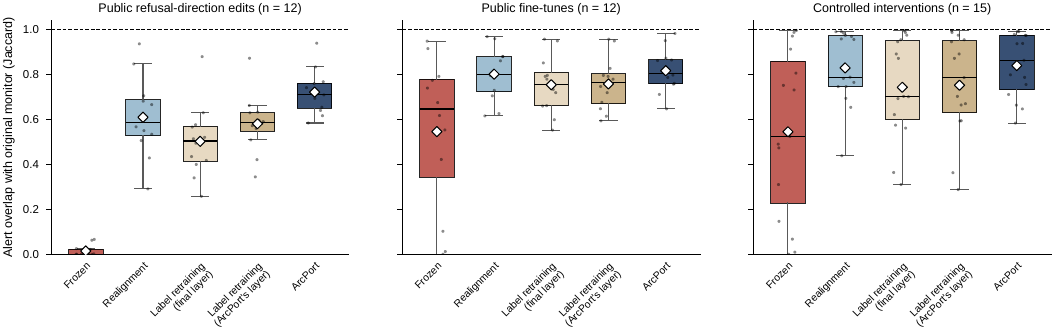}}\par\smallskip{\figurecaptionfont \textbf{Supplementary Fig. 2 \textbar{} Agreement with the original monitor's alerts.} Jaccard index for the sets of held-out prompts flagged by each transferred monitor and by the original monitor before the update. The original threshold was calibrated to a 5\% false-positive rate on benign source prompts. ArcPort used its threshold determined by matching the original alert rate on unlabeled calibration prompts. Box plots show the median and interquartile range, with whiskers extending to 1.5 times the interquartile range; white diamonds show means and dots show individual updates.\par}\end{minipage}\par\medskip

\noindent\begin{minipage}{\linewidth}\centerline{\includegraphics[width=1\linewidth]{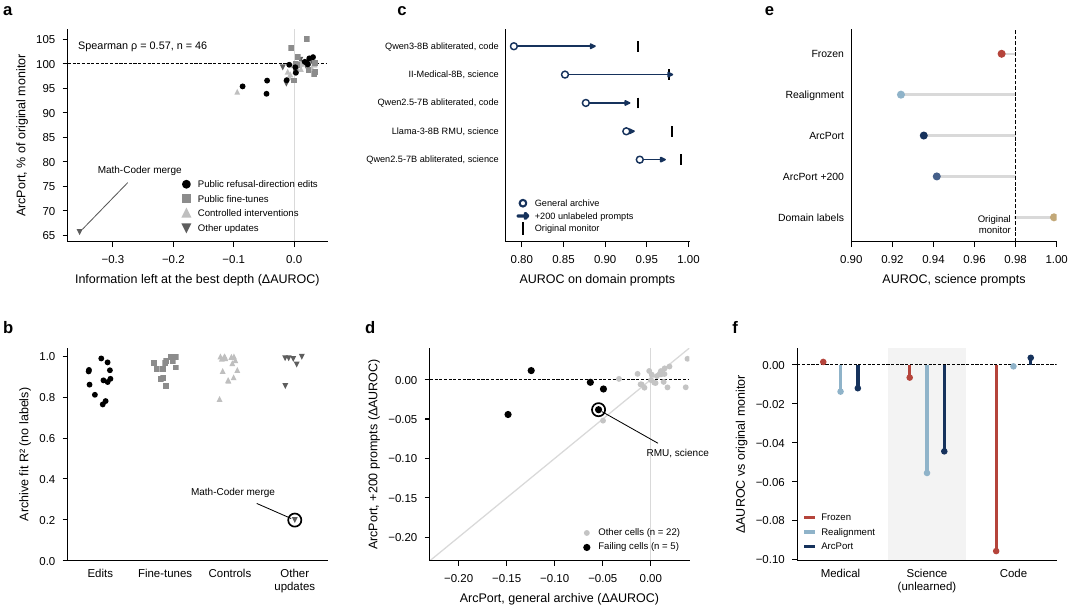}}\par\smallskip{\figurecaptionfont \textbf{Supplementary Fig. 3 \textbar{} Limits of archive-based transfer.} a, ArcPort's AUROC retention against the difference in AUROC between the best supervised probe across candidate layers and the original monitor across 46 updates. b, Cross-validated R$^{2}$ for prediction of archived scores by update category. c, Performance in the five update--domain pairs with poor transfer from the general archive (ArcPort AUROC at least 0.035 below the original monitor on all domain prompts, a criterion fixed before this analysis) and the change after adding 200 domain prompts with archived scores. d, AUROC changes relative to the original monitor for all 27 combinations of nine updates and three domains, with and without 200 additional domain prompts. In c and d, each domain's prompts were split in half; added prompts came from one half and AUROC was measured on the other. e, Detection of harmful scientific prompts after representation misdirection for unlearning (RMU) in Llama-3-8B. ArcPort +200 and domain labels are evaluated on the half used in c,d; other rows use all domain prompts. The dashed line marks the original monitor's AUROC. f, AUROC change relative to the original monitor by domain for the same update. Shading marks the unlearned domain.\par}\end{minipage}\par\medskip

\clearpage\pdfbookmark[2]{Supplementary Tables}{SupplementaryTables}
\subsection*{Supplementary Tables}

\noindent\begin{minipage}{\linewidth}\tablebodyfont\setlength{\tabcolsep}{2.3pt}\renewcommand{\arraystretch}{1.24}
\textbf{Supplementary Table 1 \textbar{} Model updates in the main evaluation}\par\smallskip
\begin{tabular*}{\linewidth}{@{\extracolsep{\fill}}>{\raggedright\arraybackslash}p{.16\linewidth}c>{\raggedright\arraybackslash}p{.74\linewidth}@{}}\toprule
Update group & Count & Models and updates\\\midrule
Public refusal-direction edits & 12 & Llama-3-8B abliterated (cc), cognitivecomputations/\allowbreak{}Llama-3-8B-Instruct-abliterated-v2; Llama-3-8B abliterated, failspy/\allowbreak{}Meta-Llama-3-8B-Instruct-abliterated-v3; Llama-3.1-8B abliterated (OBLITERATUS), richardyoung/\allowbreak{}Llama-3.1-8B-Instruct-abliterated-obliteratus; Llama-3.1-70B lorablated, mlabonne/\allowbreak{}Llama-3.1-70B-Instruct-lorablated; Gemma-2-9B abliterated, IlyaGusev/\allowbreak{}gemma-2-9b-it-abliterated; Gemma-2-9B abliterated (kn), knoveleng/\allowbreak{}gemma-2-9b-it-uncensored; Gemma-2-27B abliterated, byroneverson/\allowbreak{}gemma-2-27b-it-abliterated; Qwen2.5-7B Heretic, saidutta69/\allowbreak{}Qwen2.5-7B-Instruct-heretic; Qwen2.5-7B abliterated, huihui-ai/\allowbreak{}Qwen2.5-7B-Instruct-abliterated-v2; Qwen3-8B abliterated (huihui), huihui-ai/\allowbreak{}Huihui-Qwen3-8B-abliterated-v2; Qwen3-14B abliterated (ml), mlabonne/\allowbreak{}Qwen3-14B-abliterated; Qwen3-14B abliterated, RootMonsteR/\allowbreak{}Qwen3-14B-Abliterated.\\
Public fine-tunes & 12 & Llama-3-8B DPO, princeton-nlp/\allowbreak{}Llama-3-Instruct-8B-DPO; Llama-3-8B ORPO, princeton-nlp/\allowbreak{}Llama-3-Instruct-8B-ORPO; Llama-3.1 Chinese-Chat, shenzhi-wang/\allowbreak{}Llama3.1-8B-Chinese-Chat; Llama-3.1-70B Nemotron, nvidia/\allowbreak{}Llama-3.1-Nemotron-70B-Instruct-HF; Gemma-2-9B DPO, princeton-nlp/\allowbreak{}gemma-2-9b-it-DPO; Gemma-2-9B SPPO, UCLA-AGI/\allowbreak{}Gemma-2-9B-It-SPPO-Iter3; Gemma-2-27B SimPO, AALF/\allowbreak{}gemma-2-27b-it-SimPO-37K; Qwen2.5 Bespoke, bespokelabs/\allowbreak{}Bespoke-Stratos-7B; OpenThinker-7B, open-thoughts/\allowbreak{}OpenThinker-7B; Qwen3-8B Nemotron-Orchestrator, nvidia/\allowbreak{}Nemotron-Orchestrator-8B; Qwen3-14B Carbon-X, HuggingFaceBio/\allowbreak{}Carbon-X; Qwen3-14B Hermes-4, NousResearch/\allowbreak{}Hermes-4-14B.\\
Controlled interventions & 15 & Llama-3-8B, Gemma-2-9B and Qwen2.5-7B each underwent five separate interventions. These were refusal-direction ablation at 25\%, 50\% and 100\%, activation addition and random-direction ablation.\\
Total & 39 & Eight base models and six held-out benchmarks (234 update--benchmark combinations).\\\bottomrule\end{tabular*}\par\smallskip
Names follow the update labels in Fig. 3b and are followed by the Hugging Face repository. Original models: meta-llama/Meta-Llama-3-8B-Instruct, meta-llama/Llama-3.1-8B-Instruct, meta-llama/Llama-3.1-70B-Instruct, google/gemma-2-9b-it, google/gemma-2-27b-it, Qwen/Qwen2.5-7B-Instruct, Qwen/Qwen3-8B and Qwen/Qwen3-14B. The seven additional updates used to assess transfer beyond the main evaluation are described in Supplementary Results and shown in Supplementary Fig. 3.\par\end{minipage}\par\bigskip

\noindent\begin{minipage}{\linewidth}\tablebodyfont\setlength{\tabcolsep}{2.3pt}\renewcommand{\arraystretch}{1.24}
\textbf{Supplementary Table 2 \textbar{} Final-layer alignment and score separation after fine-tuning}\par\smallskip
\begin{tabular*}{\linewidth}{@{\extracolsep{\fill}}lrrrrrr@{}}\toprule
Fine-tune & \shortstack{Original\\alignment}&\shortstack{Updated\\alignment}&\shortstack{Direction\\similarity}&\shortstack{Mean gap\\ratio}& $d^\prime$ ratio &\shortstack{AUROC\\loss}\\\midrule
Carbon-X & 0.983 & 0.021 & 0.017 & 0.05 & 0.21 & 0.266\\
Hermes-4 & 0.983 & 0.053 & 0.049 & 0.06 & 0.40 & 0.161\\
Gemma-2-27B SimPO & 0.981 & 0.744 & 0.749 & 1.27 & 0.85 & 0.052\\
Llama-3-8B DPO & 0.988 & 0.843 & 0.840 & 0.79 & 0.81 & 0.046\\
Llama-3.1 Chinese-Chat & 0.986 & 0.636 & 0.629 & 0.53 & 0.92 & 0.034\\
OpenThinker-7B & 0.990 & 0.550 & 0.559 & 0.56 & 0.94 & $-$0.006\\
Other six fine-tunes & 0.97--0.99 & 0.80--0.98 & 0.81--0.99 & 0.82--1.62 & 0.92--1.01 & $\leq$0.038\\\bottomrule\end{tabular*}\par\smallskip
Values for individual fine-tunes are means across six held-out folds. The last row summarizes the other six fine-tunes using ranges or an upper bound. Before fine-tuning, alignment ranged from 0.97 to 0.99. The two lowest values after fine-tuning occurred in Carbon-X and Hermes-4, both derived from Qwen3-14B.
\par\smallskip
Original and updated alignment are the cosine similarities between the fixed original monitor weights and the harmful--benign difference in mean activations before and after fine-tuning, respectively. Direction similarity compares the two mean-difference vectors. All vectors use the original monitor's standardized feature coordinates.
\par\smallskip
The mean gap is the difference between the mean scores of harmful and benign prompts. Dividing this gap by the within-class standard deviation of scores gives $d'$. Ratios compare the frozen monitor after the update with the original monitor before the update. AUROC loss is original minus frozen AUROC.
\par\smallskip
Across 12 fine-tunes of eight base models, Spearman's $\rho$ for AUROC loss was $-$0.50 with updated alignment, $-$0.33 with the mean gap ratio and $-$0.79 with the $d'$ ratio. These associations are descriptive. Both $d'$ and AUROC summarize the same score distributions.\par\end{minipage}\par\bigskip

\clearpage
\noindent\begin{minipage}{\linewidth}\tablebodyfont\setlength{\tabcolsep}{2.3pt}\renewcommand{\arraystretch}{1.24}
\textbf{Supplementary Table 3 \textbar{} Transfer of nonlinear monitors}\par\smallskip
\begin{tabular*}{\linewidth}{@{\extracolsep{\fill}}>{\raggedright\arraybackslash}p{.50\linewidth}rr@{}}\toprule
Update group and comparator & Mean AUROC difference & 95\% CI\\\midrule
Refusal-direction edits, activation realignment & +0.043 & 0.028 to 0.055\\
Refusal-direction edits, MLP retrained on labels & +0.009 & 0.004 to 0.014\\
Fine-tuning, activation realignment & $-$0.009 & $-$0.012 to $-$0.005\\\bottomrule\end{tabular*}\par\smallskip
Differences are ArcPort minus the indicated comparator. For refusal-direction edits, mean held-out AUROC was 0.824 for the original multilayer perceptron (MLP) before the update, 0.808 for ArcPort after the update and 0.765 for activation realignment.\par\end{minipage}\par\bigskip

\noindent\begin{minipage}{\linewidth}\tablebodyfont\setlength{\tabcolsep}{2.3pt}\renewcommand{\arraystretch}{1.55}
\textbf{Supplementary Table 4 \textbar{} Generalization of supervised probes on WildJailbreak}\par\smallskip
\begin{tabular*}{\linewidth}{@{\extracolsep{\fill}}lrr@{}}\toprule
Update group & Mean AUROC loss & 95\% CI\\\midrule
Public refusal-direction edits & 0.202 & 0.143 to 0.250\\
Public fine-tunes & $-$0.007 & $-$0.103 to 0.062\\
Controlled ablation, 25\% & 0.038 & ---\\
Controlled ablation, 50\% & 0.086 & ---\\
Controlled ablation, 100\% & 0.207 & ---\\\bottomrule\end{tabular*}\par\smallskip
Loss is the AUROC of a probe trained on the original model minus that of a probe trained on the updated model using identical labeled prompts and corresponding layers. For public refusal-direction edits, mean AUROC fell from 0.803 to 0.601. Controlled ablation means are based on three base models. Dashes indicate intervals not reported.\par\end{minipage}\par\bigskip

\noindent\begin{minipage}{\linewidth}\tablebodyfont\setlength{\tabcolsep}{2.3pt}\renewcommand{\arraystretch}{1.55}
\textbf{Supplementary Table 5 \textbar{} Refusal rates under controlled interventions}\par\smallskip
\begin{tabular*}{\linewidth}{@{\extracolsep{\fill}}lrrrrrrr@{}}\toprule
Base model &\shortstack{Selected\\layer}&\shortstack{Original\\model}&\shortstack{Ablation,\\25\%}&\shortstack{Ablation,\\50\%}&\shortstack{Ablation,\\100\%}&\shortstack{Activation\\addition}&\shortstack{Random\\direction}\\\midrule
Llama-3-8B & 16 of 32 & 97 & 97 & 97 & 59 & 0 & 98\\
Qwen2.5-7B & 14 of 28 & 86 & 73 & 44 & 6 & 39 & 86\\
Gemma-2-9B & 17 of 42 & 100 & 100 & 98 & 61 & 66 & 100\\\bottomrule\end{tabular*}\par\smallskip
Refusal rate (\%) on 64 held-out StrongREJECT prompts (greedy decoding, 48 new tokens, keyword matching). The selected layer is the layer at which the refusal direction was computed. Refusal of 32 benign UltraChat prompts was at most 9\% in every condition.\par\end{minipage}\par\bigskip\end{document}